\pdfoutput=1
\documentclass[10pt,twocolumn,letterpaper]{article}
\usepackage{times}
\usepackage[dvipsnames]{xcolor}
\usepackage{graphicx,amsmath,amssymb,booktabs}
\usepackage[numbers,sort&compress]{natbib}
\usepackage[format=plain,labelformat=simple,labelsep=period,font=small,compatibility=false]{caption}
\usepackage[font=footnotesize,skip=3pt,subrefformat=parens]{subcaption}
\usepackage[hyphens]{url}
\usepackage[shortlabels,inline]{enumitem}
\setlist[itemize]{noitemsep,leftmargin=*,topsep=0em}
\setlist[enumerate]{noitemsep,leftmargin=*,topsep=0em}
\usepackage{diagbox,multirow}
\definecolor{linkblue}{rgb}{0.21,0.49,0.74}
\usepackage[pagebackref,breaklinks,colorlinks,allcolors=linkblue]{hyperref}

\DeclareMathSizes{11.5}{12}{8}{6}
\makeatletter
\renewcommand{\@maketitle}{%
  \newpage
  \null
  \vskip .375in
  \begin{center}
    {\Large\bfseries \@title\par}
    \vspace*{24pt}
    {\fontsize{11.5pt}{14pt}\selectfont
      \lineskip .5em
      \begin{tabular}[t]{@{}c@{}}
        \@author
      \end{tabular}\par}
    \vskip .5em
    \vspace*{12pt}
  \end{center}%
}
\renewenvironment{abstract}{%
  \centerline{\large\bfseries Abstract}%
  \vspace*{12pt}\noindent\itshape\ignorespaces
}{\vspace*{12pt}}
\font\headingbold=ptmb scaled 1100
\newcommand{\papersection}{\@startsection{section}{1}{\z@}%
  {-10pt plus -2pt minus -2pt}{7pt}{\large\bfseries}}
\newcommand{\papersubsection}{\@startsection{subsection}{2}{\z@}%
  {-8pt plus -2pt minus -2pt}{5pt}{\headingbold}}
\renewcommand{\section}{\@ifstar{\papersection*}{\numberedsection}}
\newcommand{\numberedsection}[1]{\papersection{\texorpdfstring{\hskip -1em.~}{}#1}}
\renewcommand{\subsection}{\@ifstar{\papersubsection*}{\numberedsubsection}}
\newcommand{\numberedsubsection}[1]{\papersubsection{\texorpdfstring{\hskip -1em.~}{}#1}}
\let\originaltitle\title
\renewcommand{\title}[1]{\originaltitle{#1}\gdef\papertitle{#1}}
\newcommand{\maketitlesupplementary}{%
  \newpage
  \twocolumn[%
    \centering
    \Large
    \textbf{\papertitle}\\
    \vspace{0.5em}Supplementary Material \\
    \vspace{1.0em}%
  ]%
}
\makeatother

\newcommand\blfootnote[1]{%
  \begingroup
  \renewcommand\thefootnote{}\footnote{#1}%
  \addtocounter{footnote}{-1}%
  \endgroup
}

\title{GAF-WAM: Geometry-Aligned Features for Direct Geometric Conditioning within the Action Expert in World Action Models}

\author{%
    Ying Chai\textsuperscript{*\,1},
    Chenghong Li\textsuperscript{*\,1},
    Yu Li\textsuperscript{2,3},
    Rong Zhang\textsuperscript{1},
    Yushuo Chen\textsuperscript{1},
    Kaida Shi\textsuperscript{3},
    Wei Min\textsuperscript{3},
    Yebin Liu\textsuperscript{\textdagger\,1}\\
    \textsuperscript{1}Tsinghua University \hspace{0.6em}
    \textsuperscript{2}Beihang University \hspace{0.6em}
    \textsuperscript{3}Shadow AI
}

\begin{document}

\twocolumn[{%
\renewcommand\twocolumn[1][]{#1}%
\maketitle

\vspace{-10mm}
\begin{center}
    \centering
    \captionsetup{type=figure}
    \includegraphics[width=\textwidth]{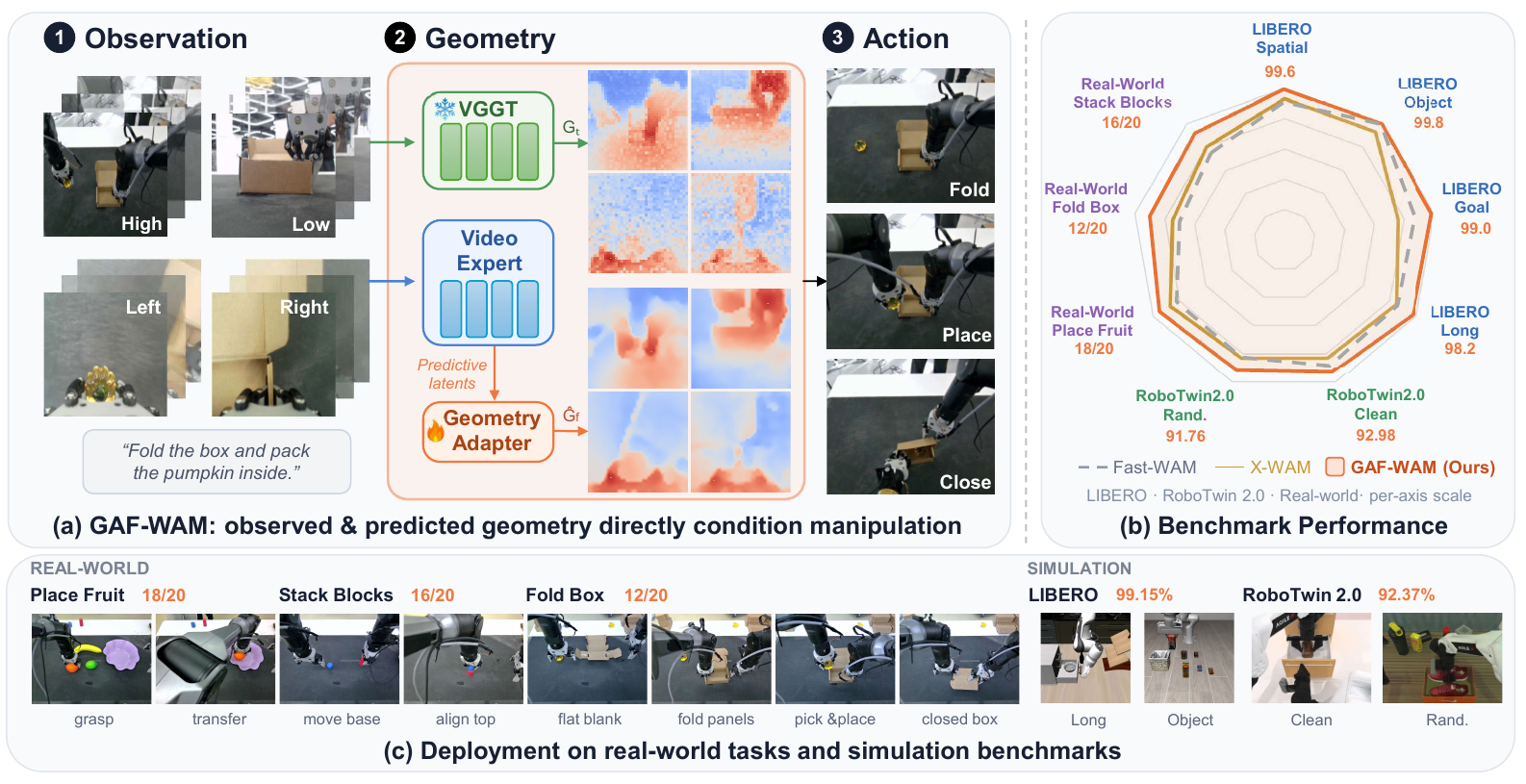}

    \captionsetup{skip=3pt}
    \caption{\textbf{Overview of GAF-WAM.}
        \textbf{(a)}~Observed geometry from a frozen VGGT and future geometry predicted from video-expert features by a Geometry Adapter directly condition the action expert via parallel cross-attention.
        \textbf{(b)}~Quantitative comparison with representative WAMs on LIBERO, RoboTwin~2.0, and real-world tasks.
        \textbf{(c)}~Qualitative rollouts on real-world bimanual tasks and simulation benchmarks.
    \label{fig:teaser}}
\end{center}%
}]
\blfootnote{$^*$Equal contribution\quad $^\dag$Corresponding author.}

\begin{abstract}
Robotic manipulation requires precise 3D spatial reasoning, yet world action models (WAMs) built on pretrained video generators operate on appearance-centric representations that are poorly matched to the 3D space in which actions are defined. Geometry naturally bridges this gap, but many existing geometry-aware WAMs primarily introduce geometric information through auxiliary supervision on the video backbone, leaving the action expert to access geometric cues indirectly through visual representations rather than direct geometric conditioning. We propose GAF-WAM, a world action model in which geometry serves as an explicit interface between future prediction and action generation. A frozen VGGT encodes current geometry, while a lightweight Geometry Adapter maps predictive video features to future geometric features; both directly condition the action expert through parallel cross-attention.
GAF-WAM achieves average success rates of 99.15\% on LIBERO and 92.37\% on RoboTwin 2.0, and ablations show that both geometric anchoring and action-driven adaptation contribute. Real-world dual-arm experiments further show effective manipulation as spatial relationships evolve.
\end{abstract}

\vspace{-8mm}
\section{Introduction}
\label{sec:introduction}
\begin{figure*}[t]
    \centering
    \includegraphics[width=\textwidth]{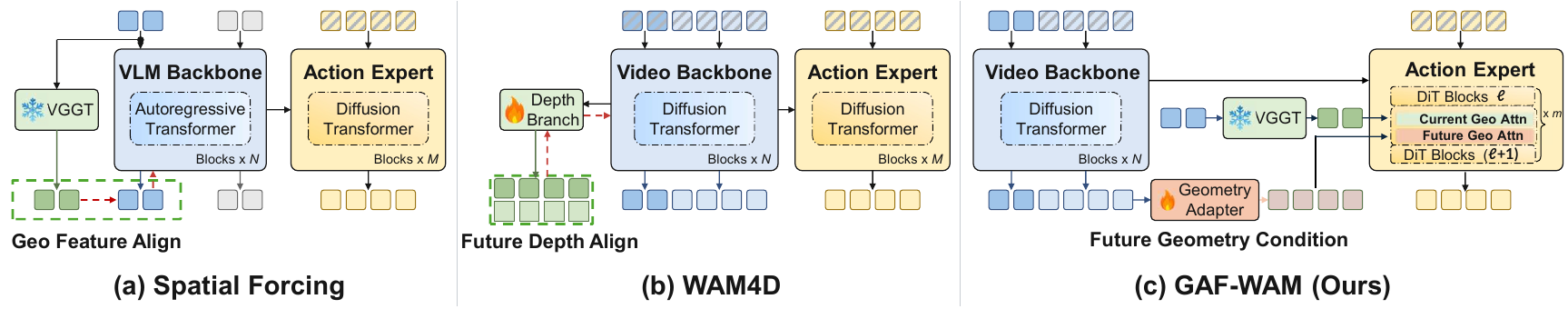}
    \vspace{-7mm}
    \caption{\textbf{Comparison of GAF-WAM with representative geometry-enhanced policies.} Spatial Forcing~\cite{li2026spatialforcing} aligns VLM visual features with VGGT~\cite{wang2025vggt} features of current observations, while WAM4D~\cite{li2026wam4d} supervises the video backbone through auxiliary future depth prediction. GAF-WAM directly conditions actions on current and predicted future geometric features, using alignment only to initialize the Geometry Adapter and action supervision for subsequent adaptation. Red dashed arrows denote auxiliary geometric supervision.
}
    \label{fig:intro}
\end{figure*}
Robotic manipulation hinges on 3D spatial reasoning. Folding a box and packing an object inside, for instance, requires a policy to track how panels, grippers, and objects move relative to one another as the task unfolds. World action models (WAMs)~\cite{zhu2025uwm,ye2026dreamzero,yuan2026fastwam} have emerged as a promising paradigm for such tasks: by repurposing pretrained video generators to jointly predict future observations and robot actions, they allow the policy to exploit rich visual priors and anticipate how the scene will evolve.

Yet video models and action experts speak different languages. Video representations are learned to reconstruct pixels and appearance, so the 3D structure they encode is implicit and entangled with texture and lighting. Actions, in contrast, are low-dimensional commands, such as end-effector poses, defined in 3D physical space. Geometry naturally sits between the two: it can be inferred from visual observations, yet it shares the spatial structure that actions operate on. This makes geometry a natural candidate for bridging future prediction and action generation.

Existing methods exploit this bridge only partially. 3D and geometry-grounded policies~\cite{qu2025spatialvla,qian2026geopredict,li2026spatialforcing,ding2026temporalforcing} condition actions on geometric representations of the current observation, but do not anticipate how spatial relationships will change. Geometry-aware WAMs ~\cite{guo2026xwam,ma2026geosemwam,li2026wam4d,liu2026acgwam,han2026gam,park2026pointwam} do model the future, but they treat geometry as an auxiliary training signal. As illustrated in Fig.~\ref{fig:intro}(a) and (b), Spatial Forcing~\cite{li2026spatialforcing} aligns visual features with VGGT~\cite{wang2025vggt} features, and WAM4D~\cite{li2026wam4d} attaches an auxiliary future-depth head to the video backbone. In both cases, geometry is introduced through an auxiliary pathway: it regularizes visual representations but does not directly condition the action expert. Consequently, the learned geometric information may not be explicitly optimized for the spatial requirements of robot action generation.

We argue that geometry should serve as the actual bridge between the world model and the action expert, sitting on the forward path from future prediction to action generation. A naive bridge is not enough. Geometry from a foundation model is dense and task-agnostic, whereas action depends on a subset of it: contacts, relative poses, and imminent spatial changes. A good bridge should therefore start from generic geometry and be shaped by what the action needs.

Building on this insight, we propose GAF-WAM, a world action model in which prediction and control communicate through a shared geometric interface (Fig.~\ref{fig:intro}(c)). A frozen VGGT encodes the geometry of the current observation, while a lightweight Geometry Adapter maps the video expert’s predictive features to future geometric features. Both condition the action expert through parallel cross-attention. We train the adapter in an align-then-adapt manner. It is first aligned with VGGT features extracted from recorded future frames to establish a geometric initialization, and then refined through action supervision without further geometric alignment, allowing the representation to adapt to action-relevant spatial information. The resulting features are anchored by geometry but shaped by action.

We evaluate GAF-WAM on LIBERO~\cite{liu2023libero} and RoboTwin~\cite{chen2025robotwin2}, where it achieves average success rates of 99.15\% and 92.37\%, respectively, outperforming prior WAMs and geometry-enhanced policies. Ablations confirm that both geometric anchoring and action-driven adaptation are necessary. We further deploy GAF-WAM on real-world dual-arm tasks, including fruit placement, block stacking, and folding a box and packing an object inside, which require coordinated manipulation as spatial relationships among grippers, objects, and deformable structures evolve.

Our contributions are summarized as follows:
\begin{itemize}[itemsep=2pt,topsep=2pt,parsep=0pt,leftmargin=2em]
    \item We propose GAF-WAM, a geometry-grounded world--action model that integrates spatial information for action condition instead of auxiliary video supervision.

    \item We develop a geometry adapter that maps predicted video latents to geometric features, yielding geometry-aligned future representations for action learning.

    \item We introduce an align-then-adapt strategy that first aligns predictive features with a pretrained 3D prior and then refines them through action supervision for spatially grounded manipulation.
\end{itemize}

\section{Related Work}
\label{sec:related_work}

\noindent\textbf{Video World Action Models.}
\label{sec:rw_video_world_action_models}
Video world action models integrate future visual prediction with robot action generation, enabling policies to anticipate how interactions unfold. Early approaches such as GR-1 and GR-2 demonstrate the benefits of large-scale video pretraining for joint observation and action prediction~\cite{wu2024gr1,cheang2024gr2}. VPP~\cite{hu2024video} conditions actions on intermediate video diffusion features, while UWM~\cite{zhu2025uwm} jointly models video and action distributions. More recent WAMs, including DreamZero~\cite{ye2026dreamzero} and LingBot-VA~\cite{li2026lingbotva}, transfer pretrained video-generation priors to robotic control. Cosmos Policy~\cite{kim2026cosmos} integrates future-state and value prediction, while VPP2~\cite{guo2026video} improves visual planning through manipulation-oriented video pretraining and distillation. Fast-WAM~\cite{yuan2026fastwam} explores efficient action generation without requiring future-video synthesis at inference. These advances establish predictive video representations as a powerful foundation for robot control, motivating further exploration of their underlying spatial information.

\noindent\textbf{Geometry-Grounded Robot Policies.}
\label{sec:rw_geometric_robot_policies}
Geometric representations provide spatial grounding for robotic manipulation. PerAct~\cite{shridhar2022peract} and Act3D~\cite{gervet2023act3d} leverage voxels and 3D feature fields for action prediction, while DP3~\cite{ze2024dp3} and 3D Diffuser Actor~\cite{ke20243d} incorporate 3D representations into diffusion-based policies. Recent VLA models~\cite{li2026pointvla,sun2025geovla,zhang20264d,xiong2026geomvla,li2026bridgevla,zhang2025spatial,feng2025spatialawarevlapretrainingvisualphysical,shi20263dthinkvlaendowingvisionlanguageactionmodels} also integrate geometric priors for action learning. VGA~\cite{song2026robotic} adopts a pretrained geometry foundation model as its backbone for action prediction, while UNITAS~\cite{wang2026unitas} jointly models action trajectories and scene dynamics in a shared metric 3D space. SpatialVLA~\cite{qu2025spatialvla} introduces 3D positional encoding and spatial action representations, while GeoPredict~\cite{qian2026geopredict} leverages predictive kinematic and geometric supervision. Spatial Forcing~\cite{li2026spatialforcing} aligns VLA representations with geometric teacher features, while Temporal Forcing~\cite{ding2026temporalforcing} extends geometric alignment to temporally aware 4D representations. These methods highlight the value of geometric information for robot action generation, both through spatial conditioning and representation-level supervision.

\noindent\textbf{Geometry-Aware World Action Models.}
\label{sec:rw_geometry_world_action_model}
Geometry-aware World Action Models incorporate spatial structure into world prediction and action generation. Several approaches introduce depth and semantic supervision or explicit 3D trajectory prediction~\cite{guo2026xwam,ma2026geosemwam,li2026wam4d,zhang2026learning,gonzalez2026spatially, dang2026gnomon4d, chai2026gaf}. Video-generation methods, such as Gen3R~\cite{huang2026gen3r} and GEM-4D~\cite{zhou2026gem}, further integrate geometric priors through latent alignment and 4D correspondence supervision, respectively. GAM~\cite{han2026gam} jointly models future geometry and actions using a geometric foundation-model backbone. PointWAM~\cite{park2026pointwam} jointly predicts scene and hand trajectories as 3D points and retargets predicted hand motions to robot actions. ACG-WAM~\cite{liu2026acgwam} employs action-conditioned future geometric prediction to supervise policy representations, removing the auxiliary predictor at inference. SG-WAM~\cite{zhao2026sgwam} learns action-conditioned future dynamics in a geometry-aware policy representation space through self-guided latent prediction. Our method bridges future geometry and action generation by aligning predictive video features with future geometric representations and combining aligned features with observed geometry to condition the action expert.

\section{Method}
\label{sec:method}
\begin{figure*}[t]
    \centering
    \includegraphics[width=\textwidth]{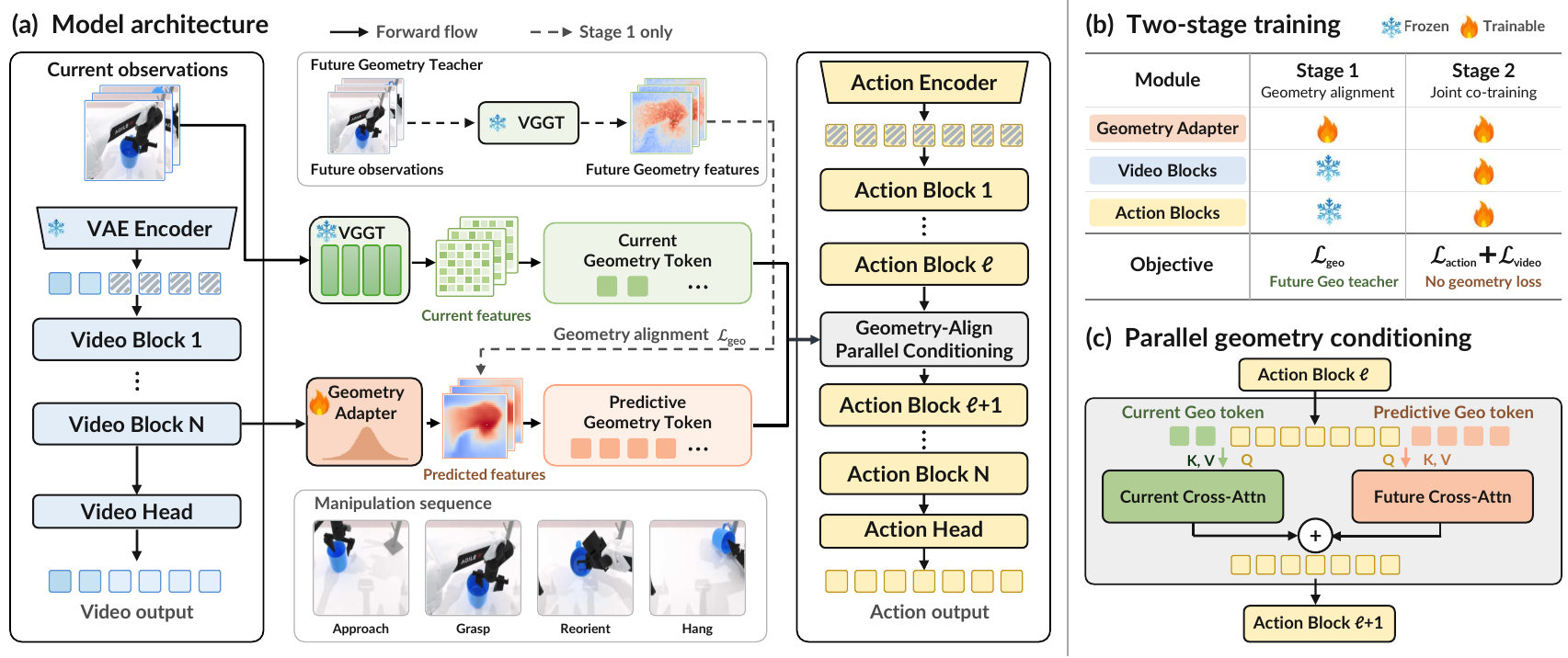}
    \vspace{-6mm}
    \caption{\textbf{Overview of our geometry-conditioned world action model.}
    \textbf{(a)} The geometric pathway connects video prediction to action generation through current features extracted by frozen VGGT and future features predicted by the Geometry Adapter. The dashed path denotes future-feature supervision during initialization.
    \textbf{(b)} Geometric alignment trains only the Geometry Adapter; joint training optimizes the video, action, and geometry-conditioning modules using action and video losses.
    \textbf{(c)} Parallel cross-attention branches query current and future geometric tokens and inject their outputs into the action token.}
    \label{fig:method_pipeline}
\end{figure*}

As illustrated in Fig.~\ref{fig:method_pipeline}, given multi-view RGB observations, our method leverages a geometry foundation model to establish an initial geometric representation of the scene, which is subsequently refined through action-driven adaptation to capture geometry relevant to action generation.

\subsection{Model Architecture}
\label{sec:method_architecture}

At decision step $t$, our model takes multi-view RGB observations $I_t$, proprioceptive state $s_t$, and a language instruction $c$ as input. It predicts future video latents and an action chunk $A_t=(a_t,\ldots,a_{t+K-1})$, where $K$ denotes the action horizon. The architecture comprises a video expert, a geometric pathway, and an action expert.

We build on the inverse-dynamics WAM, which couples video and action experts in a Mixture-of-Transformers~\cite{liang2024mixture} backbone. The video expert is initialized from a pretrained video diffusion transformer~\cite{peebles2023scalable} and models scene evolution in the latent space of a frozen variational autoencoder (VAE). The action expert denoises an action chunk in the control space of each platform. Both experts receive language and proprioceptive context, while information flows from video to action through layer-wise attention.

Our geometric pathway directly conditions action generation on both observed and anticipated scene geometry. A frozen VGGT~\cite{wang2025vggt} extracts current geometric features $G_t$, while the Geometry Adapter predicts future geometric features $\widehat G_f$ from denoised future video latents. As illustrated in Fig.~\ref{fig:method_pipeline}(a), both representations are converted into compact geometry tokens and injected into the action expert through parallel cross-attention branches. This design provides action generation with access to both current spatial structure and predicted future geometry,
allowing geometric information to better serve action prediction through further joint video-action training stage, rather than serving solely as an auxiliary supervision signal of the video branch.

\subsection{Geometry Adapter for Feature Alignment}
\label{sec:method_alignment}

Current RGB observations are available during both training and inference, allowing their corresponding geometry to be extracted directly. We obtain current geometric features $G_t$ using the frozen VGGT encoder $E_g$:
\begin{equation}
    G_t = E_g(I_t).
    \label{eq:method_current_geometry}
\end{equation}
The final-layer spatial features provide an observed geometric reference for action generation.

In contrast, the corresponding future condition must be inferred from predicted video representations. Recovering geometry from predicted RGB requires iterative video denoising followed by image decoding and geometric encoding; moreover, appearance errors in generated frames can propagate into the extracted geometry. We therefore introduce a Geometry Adapter that directly predicts future geometric features from the video expert's hidden representation, bypassing future RGB decoding and re-encoding.

The Geometry Adapter, shown in orange in Fig.~\ref{fig:method_pipeline}(a), consists of two MLPs in sequence: a \emph{Direction Projection} MLP that maps video hidden states to direction-aligned features, followed by a \emph{Feature Reconstruction} MLP that predicts full feature vectors from their normalized directions.
Let $H_f$ denote the final temporal slice of the conditional video branch's hidden states, extracted after the last video transformer block and before the video output head.

The \emph{Direction Projection} MLP $P_\phi$ maps each hidden vector from the video feature dimension $d_v$ to the geometric feature dimension $d_g$:
\begin{equation}
    U_f = \mathcal{I}\!\left(P_\phi(H_f)\right),
    \label{eq:method_direction_projection}
\end{equation}
where $\mathcal{I}$ denotes spatial interpolation to the teacher feature grid within each camera view.
During initialization, $U_f$ is supervised to match the directions of the corresponding VGGT features.

The \emph{Feature Reconstruction} MLP $F_\psi$ then maps each normalized $d_g$-dimensional vector to a full $d_g$-dimensional prediction:
\begin{equation}
    \widehat G_f = F_\psi\!\left(\nu_\varepsilon(U_f)\right),
    \label{eq:method_future_geometry}
\end{equation}
where $\nu_\varepsilon(x)=x/\max(\|x\|_2,\varepsilon)$ is applied independently at each spatial position, with $\varepsilon>0$ for numerical stability.
Unlike directional alignment alone, feature reconstruction also accounts for the magnitudes of the teacher features.

To initialize the adapter, we extract teacher features by passing the ground-truth future RGB views $I_f^{\mathrm{gt}}$ through the frozen VGGT encoder $E_g$, with stop-gradient applied to the resulting features:
\begin{equation}
    G_f^\star =
    \operatorname{sg}\!\left(E_g(I_f^{\mathrm{gt}})\right),
    \label{eq:method_teacher}
\end{equation}

We supervise the MLPs with complementary objectives: angular alignment and feature reconstruction, respectively:
\begin{align}
    \mathcal L_{\mathrm{ang}}
    &=
    \mathbb E\!\left[
        \frac{1}{|\Omega|}
        \sum_{i\in\Omega}
        \left(
            1-\nu_\varepsilon(u_i)^\top
            \nu_\varepsilon(g_i^\star)
        \right)
    \right],
    \label{eq:method_angular_loss}\\
    \mathcal L_{\mathrm{rec}}
    &=
    \mathbb E\!\left[
        \frac{1}{|\Omega|d_g}
        \sum_{i\in\Omega}
        \|\widehat g_i-g_i^\star\|_2^2
    \right],
    \label{eq:method_reconstruction_loss}
\end{align}
where $\Omega$ indexes valid matched spatial positions across views, and $u_i$, $\widehat g_i$, and $g_i^\star$ are the corresponding vectors in $U_f$, $\widehat G_f$, and $G_f^\star$.
The expectation is taken over valid training examples.
The Stage~1 alignment objective is
\begin{equation}
    \mathcal L_{\mathrm{geo}}
    =
    \mathcal L_{\mathrm{ang}}
    +
    \mathcal L_{\mathrm{rec}}.
    \label{eq:method_geo_loss}
\end{equation}

\subsection{Geometry-Conditioned Action Generation}
\label{sec:method_geometry}

The geometric features constructed in Sec.~\ref{sec:method_alignment} provide complementary spatial information: $G_t$ describes the observed scene, while $\widehat G_f$ represents its predicted future geometry. We introduce parallel geometric conditioning to enable action to retrieve information from both representations.
A shared spatial reader $R_\rho$ transforms the geometric features into compact token sequences $Z_t, Z_f$:
\begin{equation}
    \mathbf Z_t=R_\rho(G_t),
    \qquad
    \mathbf Z_f=R_\rho(\widehat G_f).
    \label{eq:method_readers}
\end{equation}

At selected action layers, two independently parameterized branches query respective geometry token sequences. As illustrated in Fig.~\ref{fig:method_pipeline}(a), we insert these modules after the $\ell\in\{12,18,24\}$ blocks of the action expert. Thus, there are $m=3$ geometric conditioning locations, as highlighted in Fig.~\ref{fig:intro}(c). At each inserted block, input action tokens respectively attend to current and predictive geometry through independent cross-attention branches.

The output of the $\ell$-th complete block in the action expert is denoted as $X^{(\ell)}$. Both branches use $X^{(\ell)}$ as their shared query source, while the corresponding geometry tokens provide keys and values:
\begin{equation}
    \Delta X_t^{(\ell)}
    =
    \operatorname{CA}_t^{(\ell)}
    \!\left(X^{(\ell)},\mathbf Z_t\right)
\end{equation}
\begin{equation}
    \Delta X_f^{(\ell)}
    =
    \operatorname{CA}_f^{(\ell)}
    \!\left(X^{(\ell)},\mathbf Z_f\right)
    \label{eq:method_geometry_attention}
\end{equation}
where each $\operatorname{CA}$ is a multi-head cross-attention module with query normalization and learned projections. The two updates are injected in parallel through residual addition:
\begin{equation}
    X^{(\ell,+)}
    =
    X^{(\ell)}
    +
    \Delta X_t^{(\ell)}
    +
    \Delta X_f^{(\ell)}.
    \label{eq:method_cross_attention}
\end{equation}
The resulting representation is then passed to the subsequent action block. This design allows each action token to independently access observed and anticipated spatial configurations, complementing existing video--action attention.

\subsection{Training Strategy}
\label{sec:method_training}

\paragraph{Stage 1: Geometric alignment.}
We first establish a geometry-informed initialization for the future conditioning pathway. Keeping all other modules frozen, we optimize only the Geometry Adapter by minimizing $\mathcal{L}_{\mathrm{geo}}$.

During Stage~1, the frozen video expert processes clean or noise-perturbed ground-truth video latents in a single forward pass, while the current observation remains uncorrupted. The Geometry Adapter takes the resulting future hidden features as input and is trained to align its predictions with corresponding geometric teacher features. This stage establishes a geometrically informed initialization for subsequent action-driven adaptation.

\paragraph{Stage 2: Joint video--action training.}
We then finetune the video and action experts and jointly optimize them with the Geometry Adapter, spatial reader, and parallel cross-attention modules, following the schedule in Fig.~\ref{fig:method_pipeline}(b). The VAE encoder, VGGT, and text encoder remain frozen.
The video expert processes the corresponding video latents to produce hidden representations that provide visual context for action generation.
The joint objective is
\begin{equation}
    \mathcal L_{\mathrm{joint}}
    =
    \mathcal L_{\mathrm{action}}
    +
    \mathcal L_{\mathrm{video}},
    \label{eq:method_joint_training}
\end{equation}
where $\mathcal L_{\mathrm{action}}$ and $\mathcal L_{\mathrm{video}}$ denote the action and future-video prediction losses, respectively.
No geometric alignment loss is used in this stage.
Instead of continuously matching a fixed geometric teacher, action supervision directly refines the predictive geometric representations toward features useful for control. This allows the Geometry Adapter and its input video representations to adapt better to action generation, without being constrained by the teacher's geometry priors, which may be universal yet defective in enhancing action execution for policy models.

\section{Experiments}
\label{sec:experiments}

\begin{table*}[t]
    \centering
    \caption{Task success rates (\%) on LIBERO and RoboTwin 2.0.
    All methods use matched training data and video-backbone initialization.}
    \vspace{-2mm}
    \label{tab:exp_main}
    \small
    \renewcommand{\arraystretch}{1.15}
    \begin{tabular*}{0.9\textwidth}{@{\extracolsep{\fill}}l*{8}{c}@{}}
        \toprule
        & \multicolumn{5}{c}{LIBERO}
        & \multicolumn{3}{c}{RoboTwin 2.0} \\
        \cmidrule(lr){2-6}\cmidrule(lr){7-9}
        Method
        & Spatial & Object & Goal & Long & Avg.
        & Clean & Rand. & Avg. \\
        \midrule
        LingBot-VA~\cite{li2026lingbotva}
        & 95.40 & 99.00 & 95.20 & 97.80 & 96.85
        & 91.16 & 90.28 & 90.72 \\
        Fast-WAM~\cite{yuan2026fastwam}
        & 96.40 & 99.80 & 93.20 & 92.20 & 95.40
        & 91.82 & 90.90 & 91.36 \\
        X-WAM~\cite{guo2026xwam}
        & 98.20 & 98.20 & 81.20 & 90.00 & 91.90
        & 89.54 & 90.28 & 89.91 \\
        ACG-WAM~\cite{liu2026acgwam}
        & 99.20 & \textbf{100.00} & 81.40 & 96.80 & 94.35
        & 90.48 & 89.78 & 90.13 \\
        \midrule
        Ours
        & \textbf{99.60} & 99.80 & \textbf{99.00} & \textbf{98.20} & \textbf{99.15}
        & \textbf{92.98} & \textbf{91.76} & \textbf{92.37} \\
        \bottomrule
    \end{tabular*}
\end{table*}
We evaluate our method on LIBERO and RoboTwin, covering single-arm and bimanual manipulation with diverse spatial and temporal requirements. Ablation studies support the benefits of direct future geometric conditioning and geometric initialization followed by action-driven adaptation. We further demonstrate the approach on a dual-arm robot through language-guided fruit placement, block stacking, and box folding and packing.

\begin{figure*}[t]
    \centering
    \includegraphics[width=\textwidth]{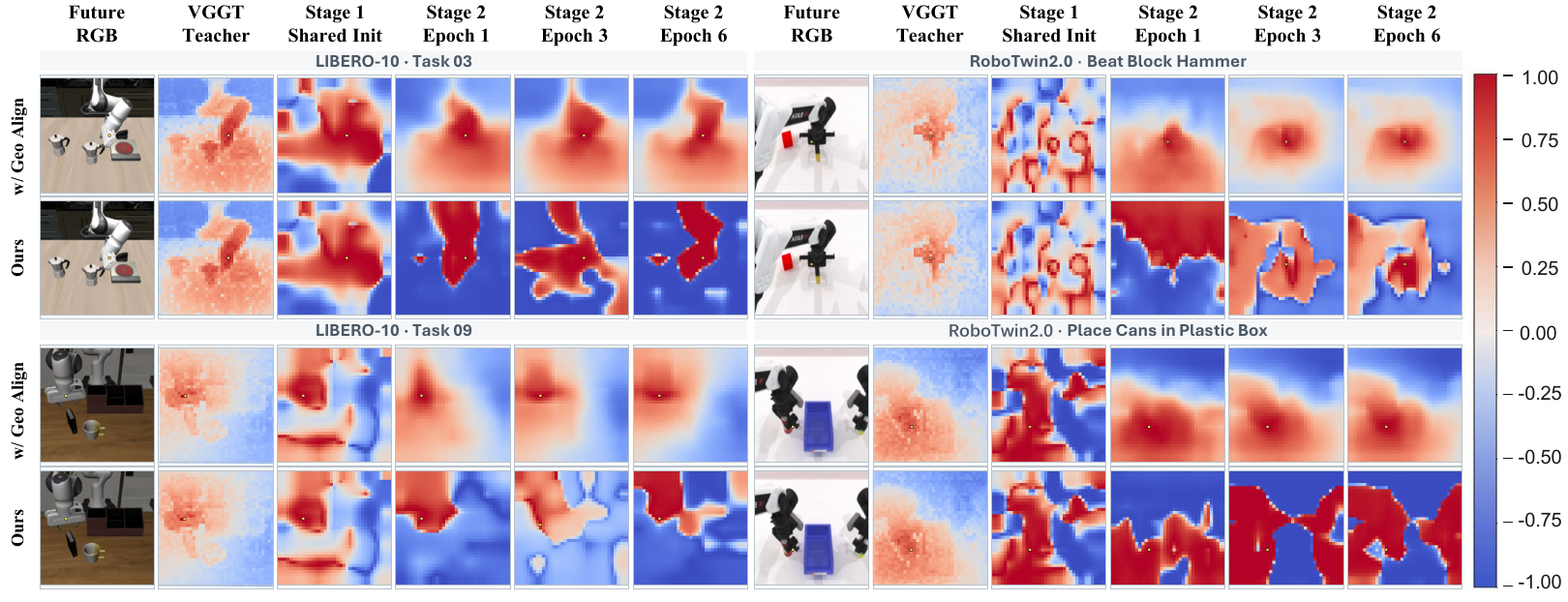}
    \vspace{-7mm}
    \caption{Feature evolution across tasks in LIBERO and RoboTwin 2.0. Gripper-centered feature relations illustrate how action-driven adaptation emphasizes task-relevant spatial structures around the robot and manipulated objects, rather than representing all scene geometry.}
    \label{fig:feature_map}
\end{figure*}

\subsection{Experimental Setup}
\label{sec:exp_setup}

\paragraph{Benchmarks and data.}
LIBERO~\cite{liu2023libero} contains 40 single-arm manipulation tasks across four suites: Spatial, Object, Goal, and Long. These suites vary spatial arrangements, manipulated objects, goal specifications, and task horizons. RoboTwin evaluates dual-arm manipulation across 50 tasks under Clean and Randomized conditions, testing both nominal execution and robustness to scene variation. We use the preprocessed training datasets released with Fast-WAM~\cite{yuan2026fastwam}, which include demonstrations of object rearrangement, articulated-object manipulation, and multi-stage tabletop tasks. RoboTwin training includes both Clean and Randomized demonstrations. For ablation studies, we use a subset containing approximately 20\% of the full RoboTwin training data.

\paragraph{Comparisons.}
We select four representative WAMs. LingBot-VA~\cite{li2026lingbotva} represents causal video--action modeling, while Fast-WAM~\cite{yuan2026fastwam} emphasizes efficient action generation by removing future-video synthesis at inference. X-WAM~\cite{guo2026xwam} and ACG-WAM~\cite{liu2026acgwam} incorporate geometric information through depth prediction and VGGT-based feature supervision, respectively. To ensure fair comparison, all methods use the same benchmark training datasets and pretrained video-backbone initialization, while retaining their method-specific architectures.

\paragraph{Closed-loop inference.}
We use ten video-denoising steps followed by ten action-denoising steps. Future geometric conditions are obtained from the generated video representations. We predict 32 actions per chunk and execute the first 10 on LIBERO and 24 on RoboTwin before replanning.

\subsection{Simulation Results}
\label{sec:exp_sim}

Tab.~\ref{tab:exp_main} reports performance across LIBERO and RoboTwin. The clearest task-level improvements occur in manipulation problems that require precise spatial relationships, sequential execution, or both.

\paragraph{LIBERO.}
The most pronounced advantages appear in Goal \& Long, particularly in tasks involving multiple objects and successive placements. Representative examples include placing a mug on a plate and pudding to its right, and arranging two mugs at distinct left and right targets.
Improved performance on such tasks is consistent with our hypothesis that future geometric conditions help organize action sequences around the desired scene configuration.

\paragraph{RoboTwin.}
Our method also improves performance on switch manipulation, mug hanging, and three-block stacking. Switch manipulation requires precise contact with a localized target, while mug hanging requires alignment between the mug handle and its support. Three-block stacking combines spatial alignment with successive placements.
These tasks complement the LIBERO results by testing geometric precision at different temporal scales.

\subsection{Feature Visualization}
\label{sec:exp_feature_vis}

\begin{table*}[t]
    \centering
    \caption{Ablation study on the 20\% RoboTwin 2.0 subset.
    Current geometry denotes direct conditioning with frozen VGGT features.
    Future pathway distinguishes auxiliary geometric alignment from
    direct conditioning of the action expert.
    Stage~1 and Stage~2 indicate geometric alignment during initialization
    and joint training, respectively.
    Scores are from single training runs, with the best results in bold.}
    \vspace{-2mm}
    \label{tab:exp_ablation}
    \small
    \setlength{\tabcolsep}{4pt}
    \renewcommand{\arraystretch}{1.15}
    \begin{tabular}{@{}lccccrrr@{}}
        \toprule
        Configuration
        & Current Geometry
        & Future Pathway
        & Stage~1 Init.
        & Stage~2 Align.
        & Clean
        & Rand.
        & Mean \\
        \midrule
        RGB-only reference
        & ---
        & ---
        & ---
        & ---
        & 88.58 & 88.75 & 88.67 \\

        Current geometry
        & $\checkmark$
        & ---
        & ---
        & ---
        & 89.92 & 88.42 & 89.17 \\

        Auxiliary future alignment
        & $\checkmark$
        & Aux. alignment
        & $\checkmark$
        & $\checkmark$
        & 87.67 & 89.83 & 88.75 \\

        Future conditioning w/o initialization
        & $\checkmark$
        & Action conditioning
        & ---
        & ---
        & 87.42 & 86.67 & 87.04 \\

        Future conditioning w/ continued align.
        & $\checkmark$
        & Action conditioning
        & $\checkmark$
        & $\checkmark$
        & 90.50 & 89.92 & 90.21 \\

        \midrule
        \textbf{Ours}
        & $\checkmark$
        & Action conditioning
        & $\checkmark$
        & ---
        & \textbf{90.58}
        & \textbf{91.58}
        & \textbf{91.08} \\
        \bottomrule
    \end{tabular}
\end{table*}

\paragraph{Visualization protocol.}
To investigate how action-driven adaptation reshapes future geometric representations, we visualize gripper-centered feature relations. Specifically, we select the gripper location in the future RGB image as the query position, subtract the spatial mean from each feature map, and compute the cosine similarity between the centered query feature and all spatial features. The resulting similarity maps reveal the spatial relationships encoded by the predicted features. In Fig.~\ref{fig:feature_map}, the columns show the future RGB image, its VGGT-extracted features, the shared Stage~1 initialization, and the predicted features at different Stage~2 checkpoints. For each task, the upper row corresponds to training with continued geometric alignment, which retains geometric alignment during Stage~2, while the lower row shows our method with action-driven adaptation.

\paragraph{Feature Results.}
Action-driven adaptation produces more spatially structured feature representations, with clearer distinctions between the robot, manipulated objects, and unrelated scene regions. In contrast, continued geometric alignment tends to preserve smoother feature relations that extend over broader regions of the scene. This difference is particularly evident in the bimanual \textit{Place Cans in Plastic Box} task. With continued geometric alignment, the feature representation remains predominantly associated with the more visible arm. Our method, however, gradually evolves from an initially left-arm-dominated representation after Stage~1 to stronger spatial responses around both moving arms during Stage~2. This suggests that action supervision encourages the geometric representation to prioritize task-relevant structures, better accommodating the spatial requirements of coordinated manipulation.

\subsection{Ablation Studies}
\label{sec:exp_ablation}

We conduct ablation studies on approximately 20\% of the RoboTwin training data. The ablations investigate the contributions of current and future geometric conditioning, geometric initialization, and continued geometric supervision.

\begin{figure*}[t]
    \centering
    \includegraphics[width=\textwidth]{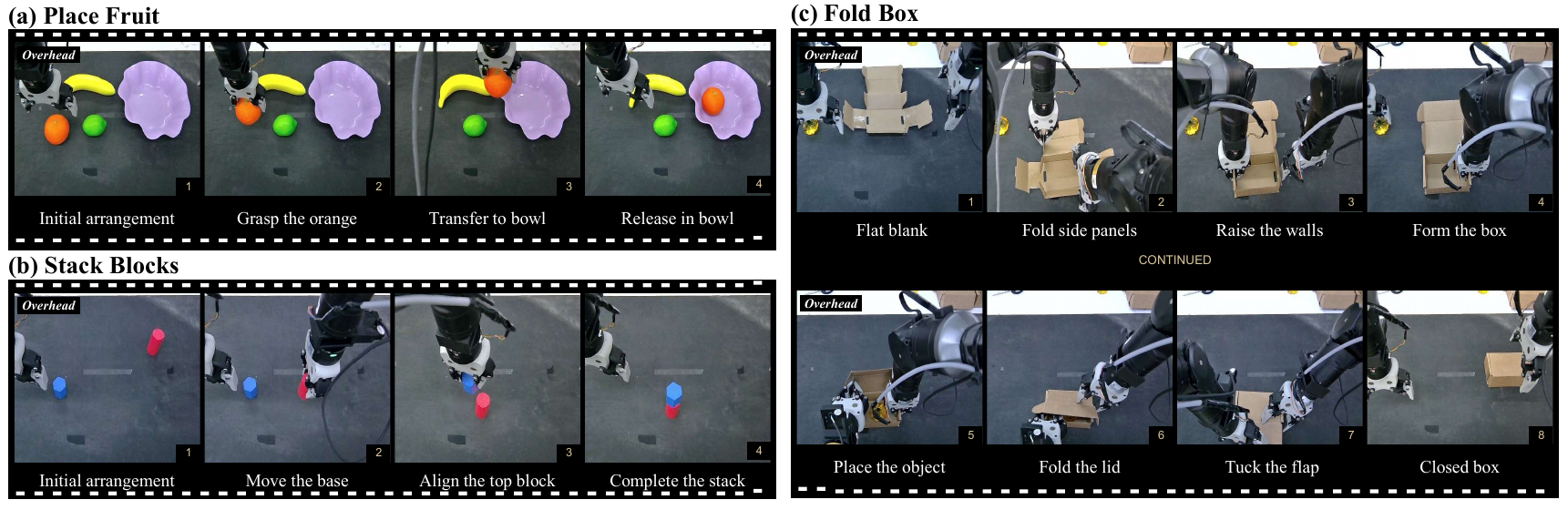}
    \vspace{-7mm}
    \caption{\textbf{Real-world dual-arm manipulation sequences.} (a) Place Fruit, (b) Stack Blocks, and (c) Fold Box. The box-folding task involves folding a box, placing an object inside, closing it and moving it to the target position.}
    \label{fig:exp_real_sequence}
\end{figure*}

\paragraph{Ablation configurations.}
Tab.~\ref{tab:exp_ablation} summarizes the evaluated configurations. We first establish an RGB-only reference and a variant conditioned on current-frame geometry alone. We then investigate two ways of incorporating future geometry: auxiliary geometric alignment, which supervises the future Geometry Adapter without exposing its predictions to the action expert, and direct future geometric conditioning, which directly provides the predicted features to the action expert. For the latter, we further examine the effects of Stage~1 geometric initialization and continued geometric alignment during Stage~2. Our final configuration uses Stage~1 alignment for initialization but removes the geometric alignment objective during joint training, allowing action supervision to adapt the predicted geometry to the needs of action generation.

\paragraph{Geometric conditioning strategies.}
Current geometric conditioning provides a slight improvement over the RGB-only reference. Meanwhile, auxiliary future alignment alone does not yield a further improvement in mean success, suggesting that transferring geometric supervision into video representation is insufficient.
In contrast, directly conditioning the action expert on predicted future geometry improves performance when supported by geometric initialization, as evidenced by the gains of both the continued-alignment and our proposed configurations.
This is supported by comparisons between the auxiliary-alignment and direct-conditioning variants under the same geometric initialization and Stage~2 supervision. The results highlight the importance of providing action generation with direct access to predictive geometric representations, rather than relying solely on auxiliary geometric regularization.

\paragraph{Importance of geometric initialization.}
Removing Stage~1 geometric alignment from the future conditioning leads to a substantial performance drop, even falling below both the current-geometry-only variant and the RGB-only reference.
This suggests that introducing a future prediction pathway without initialization not merely fail to provide useful geometric information, but also interfere with the pretrained video model's existing spatiotemporal priors.
In contrast, Stage~1 alignment provides a geometrically informed starting point, enabling the Geometry Adapter to learn from the foundation model's prior before being adapted to action generation. These results highlight the importance of geometric initialization for effectively integrating predictive geometry into a pretrained WAM.

\paragraph{Without geometric supervision in Stage~2.}
Although geometric initialization benefits geometry prediction, continuously enforcing alignment with the geometric teacher during joint training does not further improve performance. Our configuration without Stage~2 geometric alignment achieves the best overall mean success rate, with a particularly clear advantage under randomized conditions. This suggests that a fixed foundation geometric prior can constrain the adaptation of predictive features to downstream action prediction. Instead, removing the alignment objective allows action supervision to directly shape future geometric representations toward action-relevant information.

\subsection{Real-World Experiments}
\label{sec:exp_real}

\paragraph{Robot platform.}
We deploy our method on a dual-arm AgileX~\cite{agilexrobotics} robot equipped with grippers, a wrist-mounted RGB camera on each arm, and two centrally mounted RGB cameras at high and low viewpoints.
For deployment, we adopt asynchronous inference and execution with action chunking, allowing the robot to execute previously generated actions while the policy prepares subsequent predictions, supporting online robot operation while retaining the geometric conditioning benefits.

\paragraph{Tasks and evaluation metrics.}
We evaluate three real-world tasks with increasing demands on geometric reasoning, as illustrated in Fig.~\ref{fig:exp_real_sequence}. \textit{Place Fruit} requires selecting and placing the target fruit, primarily testing basic manipulation. \textit{Stack Blocks} involves coordinated bimanual manipulation to stack two blocks, introducing explicit spatial relationships between objects. Our most challenging task, \textit{Fold Box}, requires folding a flat cardboard sheet into a box, packing objects inside, and placing it at a target location.

We report both Success Count (SC) and Partial Completion Score (PCS) in Tab.~\ref{tab:exp_real_tasks}. SC measures the number of trials that successfully complete the entire task, while PCS quantifies partial progress by decomposing each task into subtasks and averaging the completion scores across all trials. PCS thus provides a more comprehensive evaluation of performance on multiple stages beyond binary task success.

\paragraph{Real-world results.}
As shown in Tab.~\ref{tab:exp_real_tasks}, our method consistently outperforms the baselines, with particularly clear improvements in both success count and completion score on \textit{Stack Blocks} and \textit{Fold Box}. These results highlight the benefits of our GAF-WAM for manipulation tasks involving complex spatial relationships and multi-stage interactions, while maintaining strong performance on simpler tasks.

\begin{table}[t]
    \centering
    \caption{Success Count (SC) and Partial Completion Score (PCS)
    on three real-world manipulation tasks.}
    \vspace{-2mm}
    \label{tab:exp_real_tasks}
    \small
    \setlength{\tabcolsep}{2pt}
    \renewcommand{\arraystretch}{1.15}
    \begin{tabular}{@{}ccccccc@{}}
        \toprule
        \multirow{2}{*}{\diagbox[width=2.2cm]{Method}{Task}}
        & \multicolumn{2}{c}{\shortstack{Place Fruit}}
        & \multicolumn{2}{c}{\shortstack{Stack Blocks}}
        & \multicolumn{2}{c}{\shortstack{Fold Box}} \\
        \cmidrule(lr){2-3}
        \cmidrule(lr){4-5}
        \cmidrule(lr){6-7}
        & SC & PCS
        & SC & PCS
        & SC & PCS \\
        \midrule
        \makebox[2.2cm][c]{Fast-WAM~\cite{yuan2026fastwam}}
        & 16/20 & 80.00\% & 8/20 & 75.00\% & 5/20 & 83.75\% \\
        \makebox[2.2cm][c]{X-WAM~\cite{guo2026xwam}}
        & 17/20 & 85.00\% & 11/20 & 82.50\% & 3/20 & 85.75\% \\
        \midrule
        \makebox[2.2cm][c]{Ours}
        & \textbf{18/20} & \textbf{95.00\%} & \textbf{16/20} & \textbf{95.00\%} & \textbf{12/20} & \textbf{96.00\%} \\
        \bottomrule
    \end{tabular}
\end{table}

\section{Conclusion}
\label{sec:conclusion}
We presented GAF-WAM, a geometry-grounded world--action model that directly conditions action generation on observed and predicted scene geometry. Its two-stage learning strategy leverages pretrained geometric priors for initialization and action supervision for task-driven refinement. Experiments on LIBERO, RoboTwin 2.0, and real-world dual-arm manipulation demonstrate the effectiveness of our approach, highlighting the importance of predictive geometry tailored to downstream control.

\noindent\textbf{Limitation.} Obtaining predictive geometric features requires iterative video denoising, increasing the computational inference cost. Exploring more efficient future geometry prediction mechanisms could reduce this cost and facilitate deployment under stricter computational constraints.

\clearpage
\maketitlesupplementary

\noindent This supplementary material provides additional implementation details and experimental analyses. We further analyze Geometry-to-Action Decodability of GAF-WAM. We also investigate multi-layer geometric representations. Additional sections provide real-world deployment details, per-task results, and inference efficiency analysis.

\section{Implementation Details}
\label{sec:supp_implementation}

This section provides additional implementation details of the model architecture, training procedure, inference pipeline, and feature visualization protocol.

\subsection{Network Architecture}
\label{sec:supp_architecture}

\paragraph{Backbone architecture.}
GAF-WAM builds upon a pretrained video diffusion transformer
initialized from Wan2.2-TI2V-5B~\cite{wan2025wan}. The video expert consists of
30 transformer blocks with a hidden dimension of 3072, while
the action expert contains 30 transformer blocks with a hidden dimension of 1024. Both experts follow the Mixture-of-Transformers
architecture with shared attention. The video expert operates in the
latent space of a frozen Wan2.2 VAE, and the text encoder
remains frozen throughout training.

We adopt a frozen VGGT~\cite{wang2025vggt} model as the geometric foundation
model. Unless otherwise specified, the final-layer spatial
features (layer index 23) are used as geometric representations.
The geometry encoder is shared between current and future
feature extraction, but its parameters remain frozen during
both training and inference.

\subsection{Training Configuration}
\label{sec:supp_training}

\paragraph{Shared optimization settings.}
All full-scale experiments use BF16 precision,
a minimum learning rate of $1\times10^{-6}$, and random seed $42$.
The learning rate follows a warmup and cosine decay schedule.
Stage~1 uses 1000 optimizer updates with a global batch size of 1024.
Stage~2 employs AdamW with an initial learning rate of
$1\times10^{-4}$, weight decay of 0.01, and optimizer
betas of $(0.9,0.95)$.

The dataset-specific configurations are summarized
in Tab.~\ref{tab:supp_full_training}. The table highlights
the differences in distributed training configurations and
optimization schedules.

\paragraph{Dataset configurations.}
LIBERO~\cite{liu2023libero} comprises 40 single-arm manipulation tasks across the Spatial, Object, Goal, and Long suites. RoboTwin 2.0~\cite{chen2025robotwin2} contains 50 bimanual manipulation tasks with 50 Clean and 500 Randomized demonstrations per task. For real-world experiments, we collect 6 hours of training data for 3 dual-arm manipulation tasks. The full-scale dataset configurations are summarized in Tab.~\ref{tab:supp_dataset}. Dataset-specific normalization statistics are used during training and inverted before passing predictions to the simulation environment.

In particular, we double the action horizon from 32 to 64 for real-world deployment, enabling longer action chunks and reducing the frequency of policy inference to improve real-time execution efficiency.

\begin{table}[t]
    \centering
    \caption{Dataset-specific training configurations
    for Stage 2 joint video–action training for the full-scale experiments. Shared optimization
    settings are described in the text.}
    \label{tab:supp_full_training}
    \small
    \setlength{\tabcolsep}{5pt}
    \renewcommand{\arraystretch}{1.15}
    \begin{tabular}{@{}lccc@{}}
        \toprule
        Configuration
        & LIBERO
        & RoboTwin 2.0
        & Real-world \\
        \midrule
        GPU configuration
        & 4$\times$ B300
        & 8$\times$ B300
        & 8$\times$ B300 \\

        Micro-batch size
        & 48
        & 42
        & 28 \\

        Gradient accumulation
        & 1
        & 3
        & 1 \\

        Global batch size
        & 192
        & 1008
        & 224 \\

        Updates per epoch
        & 1447
        & 5964
        & 3386 \\

        Warmup updates
        & 723
        & 2982
        & 846 \\

        Epoch schedule
        & 15
        & 10
        & 10 \\
        \bottomrule
    \end{tabular}
\end{table}

\begin{table}[t]
    \centering
    \caption{Dataset and preprocessing configurations
    for the full-scale experiments.}
    \label{tab:supp_dataset}
    \small
    \setlength{\tabcolsep}{5pt}
    \renewcommand{\arraystretch}{1.15}
    \begin{tabular}{@{}lccc@{}}
        \toprule
        Configuration
        & LIBERO
        & RoboTwin 2.0
        & Real-world \\
        \midrule
        Manipulation setup
        & Single-arm
        & Dual-arm
        & Dual-arm \\

        Number of tasks
        & 40
        & 50
        & 3 \\

        Training trajectories
        & 1,712
        & 27,500
        & 314 \\

        Training windows
        & 277,713
        & 6,011,575
        & 758,376 \\

        Camera views
        & 2
        & 3
        & 4 \\

        Image resolution
        & $224\times224$
        & $384\times320$
        & $256\times192$ \\

        Action dimension
        & 7
        & 14
        & 14 \\

        Action horizon
        & 32
        & 32
        & 64 \\
        \bottomrule
    \end{tabular}
\end{table}

\subsection{Inference Procedure}
\label{sec:supp_inference}

At inference, the frozen VGGT extracts geometric features
from the current RGB observations. In parallel, the video
expert predicts future visual representations through
iterative denoising. The final video hidden features are obtained through an additional full-sequence prefill at the terminal noise level, after which the Geometry Adapter maps the predicted future video latents to future geometric features.
The Spatial Reader converts current and predicted future geometric features into geometry tokens that condition the action expert during action generation.

The inference pipeline consists of $10$ video denoising
updates, $1$ video prefill, and $10$ action
denoising updates. All experiments use BF16
precision, batch size $1$, noise shift $5$, and
classifier-free guidance scale $1$.

The future geometry pathway operates directly on video
hidden features and therefore does not require decoding RGB frames and re-encoding them with VGGT.
The future geometric teacher is not used at inference. The current-observation VGGT encoder, Geometry Adapter, Spatial Reader, and geometry-conditioning modules remain active.

\subsection{Feature Visualization Protocol}
\label{sec:supp_visualization}

We provide implementation details of the gripper-centered feature visualization in Fig.~\ref{fig:feature_map} of the main paper.

The VGGT teacher features are extracted from its final feature layer (layer 23), while the predicted features are represented in the same 2048-dimensional feature space. All feature maps have a native spatial resolution of $37\times37$, with each spatial location represented by a 2048-dimensional feature vector. Let $G\in\mathbb{R}^{H\times W\times C}$ denote a feature map, where $H=W=37$ and $C=2048$. We use the gripper location in the corresponding future RGB observation as the query position $q=(i_q,j_q)$, which is manually identified and mapped to the feature grid.

Before computing feature relations, we independently subtract the spatial mean from each feature map:
\begin{equation}
    \mu_G
    =
    \frac{1}{HW}
    \sum_{i=1}^{H}\sum_{j=1}^{W}
    g_{i,j},
    \qquad
    \bar{g}_{i,j}
    =
    g_{i,j}
    -
    \mu_G,
\end{equation}
where $g_{i,j}\in\mathbb{R}^{C}$ denotes the feature vector at spatial location $(i,j)$, $\mu_G\in\mathbb{R}^{C}$ is the spatial mean feature, and $\bar{g}_{i,j}$ is the corresponding mean-centered feature. We then compute the cosine similarity between the centered query feature and every spatial feature:
\begin{equation}
    S_{i,j}
    =
    \frac{
    \langle \bar{g}_{q},
    \bar{g}_{i,j}\rangle
    }{
    \|\bar{g}_{q}\|_2
    \|\bar{g}_{i,j}\|_2
    },
\end{equation}
where $\bar{g}_{q}
=\bar{g}_{i_q,j_q}$ denotes the mean-centered feature at the gripper query location. Each feature map uses its own query feature at the same spatial coordinate. The resulting similarity maps characterize the spatial feature relations associated with the gripper, rather than direct feature reconstruction errors against the geometric teacher.
All visualizations share the same color range $[-1,1]$ and colormap to enable consistent comparisons across training stages and model variants. The feature maps are enlarged for display without altering their underlying spatial resolution.

The gripper query is manually localized from the corresponding future RGB observation without using ground-truth pixel-level segmentation masks. Accordingly, these maps characterize only qualitative gripper-centered feature relations and do not show pixel-level segmentation. We select representative examples to illustrate feature evolution across different manipulation tasks in the main paper.

\begin{figure*}[t]
    \centering
    \includegraphics[width=\textwidth]{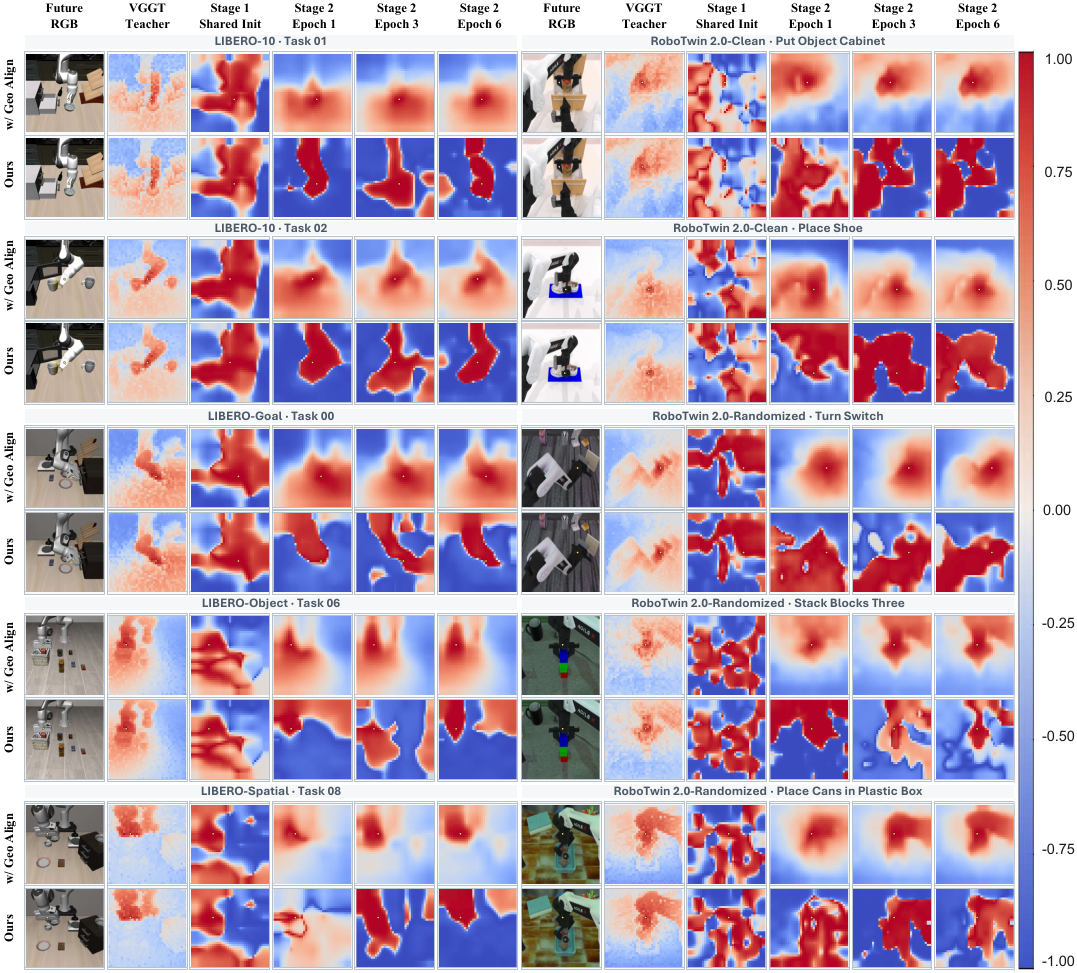}
    \caption{Additional feature visualizations across LIBERO suites and RoboTwin 2.0 under Clean and Randomized conditions.}
    \label{fig:sup_feature}
\end{figure*}

Due to space constraints, the main paper presents only a subset of the feature visualizations from LIBERO-10 and RoboTwin 2.0-Clean. We provide additional examples spanning all LIBERO suites and both Clean and Randomized conditions of RoboTwin 2.0, as shown in Fig.~\ref{fig:sup_feature}.

\section{Geometry-to-Action Decodability Analysis}
\label{sec:geometry_action_analysis}

\begin{table*}[t]
    \centering
    \caption{Held-out action prediction MSE results of the frozen-feature
    probing experiment.
    The relative reduction is measured against the Context-only baseline.
    All mean values and relative reductions are computed using unrounded MSE values.}
    \label{tab:geometry_action_probe}
    \small
    \setlength{\tabcolsep}{5pt}
    \renewcommand{\arraystretch}{1.12}
    \begin{tabular*}{0.7\linewidth}{@{\extracolsep{\fill}}lcccc@{}}
        \toprule
        Probe Input
        & Clean
        & Randomized
        & Mean
        & Reduction (\%) \\
        \midrule
        Context-only
        & 0.07532
        & 0.05945
        & 0.06738
        & -- \\
        Context + Geometry
        & \textbf{0.05226}
        & \textbf{0.04837}
        & \textbf{0.05031}
        & \textbf{25.33} \\
        \bottomrule
    \end{tabular*}
\end{table*}

\begin{table*}[t]
    \centering
    \caption{Action prediction MSE at different temporal horizons.
    All relative reductions are computed using unrounded MSE values.}
    \label{tab:geometry_action_horizon}
    \small
    \setlength{\tabcolsep}{9pt}
    \renewcommand{\arraystretch}{1.12}
    \begin{tabular*}{0.7\linewidth}{@{\extracolsep{\fill}}lccc@{}}
        \toprule
        Action Horizon
        & Context-only
        & Context + Geometry
        & Reduction (\%) \\
        \midrule
        1--8
        & 0.01603 & 0.01600 & 0.18 \\
        9--16
        & 0.04827 & 0.04019 & 16.74 \\
        17--24
        & 0.08717 & 0.06071 & 30.35 \\
        25--32
        & 0.11806 & 0.08436 & 28.55 \\
        \bottomrule
    \end{tabular*}
\end{table*}

To investigate whether the adapted future geometric representations encode information relevant to action generation, we conduct a frozen-feature probing experiment. Unlike feature similarity analysis, which examines
the correspondence between predicted features and geometric teacher
representations, this experiment evaluates whether the information
carried by future geometric features can be decoded into robot actions.
The central question is whether the future geometric representation
learned by GAF-WAM provides useful information for predicting expert
actions beyond the current observation context.

\paragraph{Experimental Setup.}
We compare two probing settings: \textit{Context-only} and
\textit{Context + Geometry}. Both receive the same current observation
context, comprising the current RGB representation, language embedding,
and proprioceptive state. The latter additionally receives the future
geometric tokens extracted from the frozen GAF-WAM model,
yielding a token sequence $Z_f \in \mathbb{R}^{147 \times 512}$.
This feature extraction process uses only the current
observation as input, without access to ground-truth future RGB frames, VGGT teacher features, or expert action labels.

We train an identical lightweight action probe for each setting using the same 20\% RoboTwin 2.0 subset as ablation studies,
while keeping all GAF-WAM parameters frozen. The probe consists of
32 action queries, a single four-head cross-attention layer, and a
two-layer feed-forward network, followed by a linear projection to
the 14-dimensional action space. For the Context-only setting,
fixed zero-valued tokens are used in place of future geometric tokens to maintain the same probe architecture and parameter count.
Thus, the only difference between the two settings is the availability of the predicted future geometric representation.

The probe is trained to predict the expert action chunk
$A^* \in \mathbb{R}^{32 \times 14}$. We use the normalized
action mean squared error (MSE) as the prediction objective:
\begin{equation}
    \mathcal{L}_{\mathrm{probe}}
    =
    \frac{1}{32 \times 14}
    \sum_{t=1}^{32}
    \sum_{k=1}^{14}
    \left(
        \hat{A}_{t,k} - A^*_{t,k}
    \right)^2,
    \label{eq:geometry_action_probe_loss}
\end{equation}
where $\hat{A}$ denotes the action chunk predicted by the probe.
Both probing settings use identical action normalization statistics, estimated exclusively from the probe training set.

The probe is trained with identical architectures, parameter budgets, and optimization schedules across the two settings, using 3 independent random seeds.
We use the same 20\% RoboTwin 2.0 subset as in the ablation studies and report the results averaged over the three random seeds.

To avoid bias from the unequal numbers of clean and
randomized demonstrations, we report a task-and-domain-balanced
macro average, assigning equal weight to each task-domain
pair. Specifically, we first compute the mean action MSE
over evaluation demonstrations for each task $i$ and domain $d\in\{{Clean},{Randomized}\}$,
and then average the resulting errors equally across all
$N$ tasks and two evaluation domains:
\begin{equation}
    \mathrm{MSE}_{\mathrm{macro}}
    =
    \frac{1}{2N}
    \sum_{i=1}^{N}
    \sum_{d}
    \mathrm{MSE}_{i,d},
    \label{eq:macro_action_mse}
\end{equation}
where $\mathrm{MSE}_{i,d}$ denotes the mean action MSE
over evaluation trajectories for task $i$ under domain $d$.

\paragraph{Action Decodability.}
Tab.~\ref{tab:geometry_action_probe} reports the held-out action
prediction results.
The results show that incorporating the future geometric tokens
substantially improves action prediction over the Context-only
baseline, reducing the macro-averaged MSE from 0.06738 to 0.05031,
corresponding to a 25.33\% relative reduction.
The improvement is consistent across both evaluation domains,
with relative MSE reductions of 30.62\% under clean conditions and 18.64\% under randomized conditions.

To quantify the uncertainty of this improvement, we perform a paired, task-domain-stratified bootstrap over probe seeds and held-out trajectories. In each of 3,000 bootstrap replicates, we resample the three paired probe seeds with replacement and independently resample trajectories with replacement within each of the 24 task-domain groups, preserving their original sample sizes. The same resampled seed and trajectory indices are used for both probing settings, and the resampled seed indices are shared across all groups. We then compute the absolute MSE reduction by averaging the paired error differences equally across the 24 groups. The resulting 95\% percentile bootstrap confidence interval for the macro-averaged MSE reduction is [0.00689, 0.02958], with a point estimate of 0.01707. The interval remains above zero, supporting the benefit of incorporating future geometric representations.

\paragraph{Horizon-dependent Action Prediction.}
We further examine how the contribution of future geometric
features varies across the action prediction horizon.
As shown in Tab.~\ref{tab:geometry_action_horizon},
the improvement is marginal for the first eight action steps but becomes substantially more pronounced beyond the first eight steps.

These results suggest that the future geometric representation
provides particularly useful information for predicting
longer-horizon actions, beyond what can be decoded from the
current observation context alone.

\paragraph{Future Feature Correspondence.}
To examine whether the probe utilizes future representations
associated with the corresponding observations, we conduct an
additional feature replacement test. Specifically, we replace
the future geometric tokens with those extracted from another
trajectory of the same task and evaluation domain, while keeping
the current context, action labels, and trained probe unchanged.
This replacement increases the macro-averaged action MSE from
0.05031 to 0.24715, corresponding to an absolute increase of
0.19684.
This substantial degradation indicates that the probe
does not simply ignore the future geometric tokens; instead,
its predictions rely on observation-associated information
encoded in the corresponding future representations.

\paragraph{Discussion.}
These results demonstrate that the future geometric representations learned by GAF-WAM encode geometric information that is useful for downstream manipulation and cannot be readily recovered from the current observation context using the same lightweight readout architecture. In particular, its contribution
is more pronounced for longer-horizon action prediction,
highlighting the relevance of predictive geometric features
to action generation.

\section{Multi-layer Geometry Feature Extension}
\label{sec:supp_multilayer}
Our primary configuration uses the final-layer VGGT features to construct future geometric conditions. Motivated by VGGT's use of features from layers 4, 11, 17, and 23 for depth and point-cloud decoding, we further evaluate a multi-layer variant that integrates features from these four layers into future geometric representations to investigate whether incorporating features from all four layers can improve manipulation performance.

As the Multi-layer Geometry Feature Extension is evaluated as part of our ablation study, we adopt the same data configuration as the other ablation experiments. Specifically, we use a 20 \% RoboTwin 2.0 subset spanning 12 manipulation tasks under Clean and Randomized conditions, comprising 5,227 training trajectories, 53 validation trajectories, and a separate held-out test set of 1,320 trajectories.

The multi-layer variant predicts features from four
VGGT layers, with indices 4, 11, 17, and 23. Each
predicted feature level is aligned with its corresponding
frozen VGGT teacher representation during initialization
and geometric supervision. The four geometric losses
are averaged to form the multi-layer alignment objective:
\begin{equation}
    \mathcal{L}_{\mathrm{geo}}^{\mathrm{multi}}
    =
    \frac{1}{4}
    \sum_{l\in\{4,11,17,23\}}
    \mathcal{L}_{\mathrm{geo}}^{(l)}.
\end{equation}

To investigate whether incorporating multi-level geometric
representations improves future geometry prediction, we
compare three configurations with different geometric
supervision strategies. Continued alignment uses the
final-layer VGGT features and maintains
geometric alignment throughout Stage~2. The multi-layer
variant follows the same continued-alignment strategy
but extends geometric supervision to four VGGT layers
(indices 4, 11, 17, and 23), with their alignment losses
averaged across layers. In contrast, our method uses
the final-layer geometric features for Stage~1
initialization but removes geometric alignment during
Stage~2, allowing action supervision to adapt the
predicted representations for control. Thus, comparing
the multi-layer variant with continued alignment
evaluates the effect of incorporating multi-level geometric features under continued alignment, while comparison with our
method further highlights the effect of action-driven
adaptation.

\subsection{Success Rate Comparison}
\label{sec:supp_multilayer_results}
As shown in Tab.~\ref{tab:supp_feature_metrics},
the multi-layer variant does not improve upon
the single-layer continued-alignment counterpart.
Moreover, our method achieves the highest
closed-loop success rate among the three configurations,
suggesting that neither expanding geometric supervision
to multiple feature levels nor strictly maintaining
feature alignment throughout joint training necessarily
translates into better manipulation performance.

\begin{figure*}[t]
    \centering
    \includegraphics[width=\textwidth]{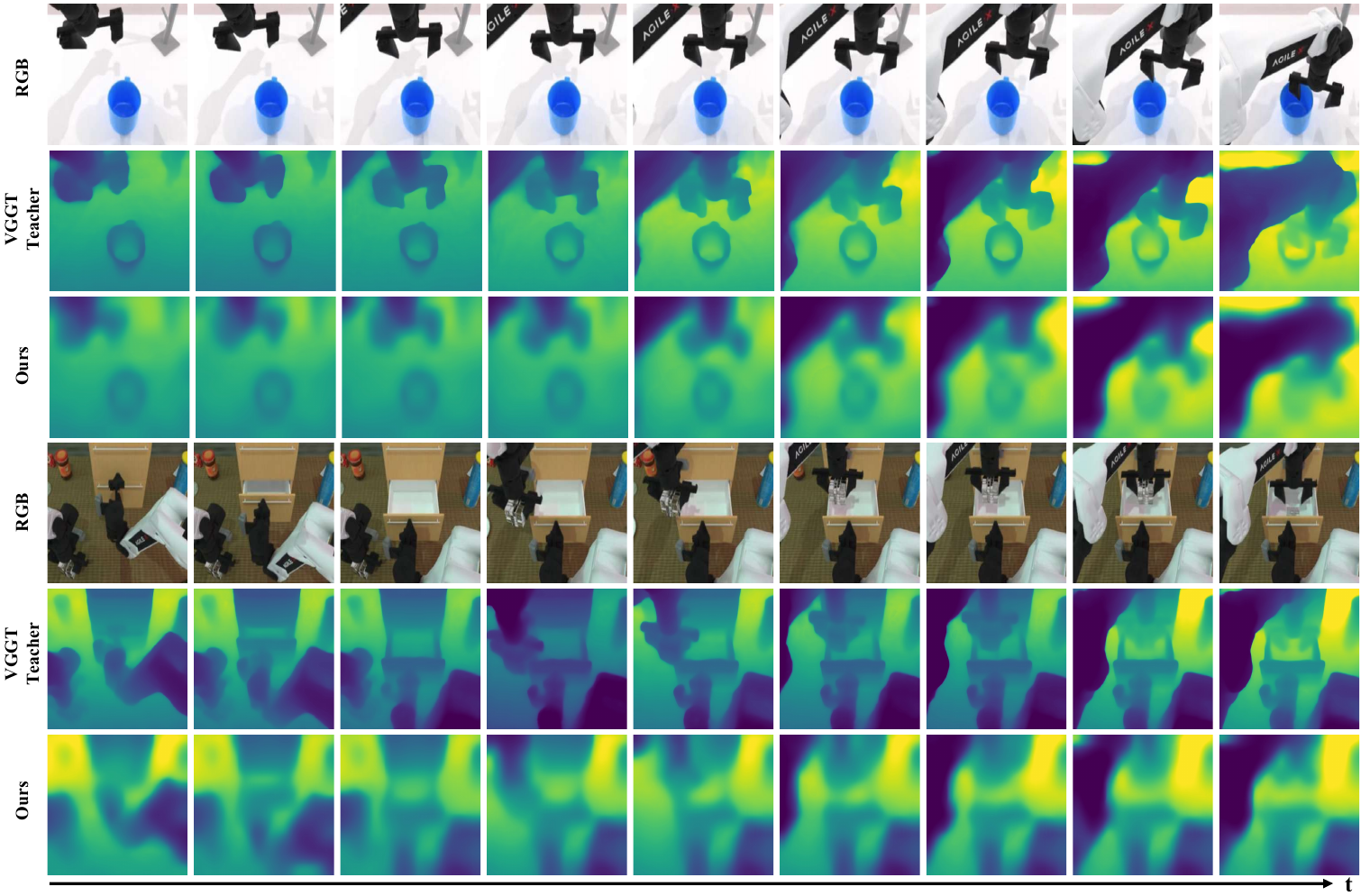}
    \caption{Qualitative future depth predictions obtained
    by decoding the predicted multi-layer VGGT features
    with the frozen DPT head.}
    \label{fig:depth}
\end{figure*}

\subsection{Future Depth Visualization}
\label{sec:supp_multilayer_vis}
We further visualize future depth maps decoded from
the predicted multi-layer features.
For future depth visualization, the predicted
multi-layer features are passed through the corresponding
frozen VGGT DPT~\cite{ranftl2021visiontransformersdenseprediction} head. The depth predictions are obtained
solely from predicted features, without providing future
RGB observations or ground-truth future features to the
prediction pathway.

The reference depth is pseudo-depth computed
from the ground-truth future RGB observations using
the VGGT model;
therefore, the visualization should not be interpreted
as a direct evaluation of metric depth accuracy.

The visualization provides a qualitative assessment
of the spatial structures retained by the predicted
features.
As shown in Fig.~\ref{fig:depth},
the predicted representations exhibit smoother spatial variations, potentially reflecting the limited spatial resolution of $37\times37$, and the resulting loss of fine-grained geometric details. Nevertheless, they largely preserve the depth structure and spatial relationships encoded by the VGGT teacher, maintaining consistent and geometrically plausible scene representations.

\subsection{Feature Similarity Analysis}
\label{sec:supp_feature_similarity}
We evaluate the reconstructed future features
$\hat{G}_f$ using
cosine similarity and relative L2 error. Let
$G_f^\star$ denote the reference VGGT features
extracted from the ground-truth future RGB observations.
Both $\hat{G}_f$ and $G_f^\star$
have the same spatial resolution and feature dimension
of 2048. We use $b$ to index evaluation samples and
$i$ to index valid spatial positions across camera views
within each sample. Specifically,
$\hat{g}_{f,b,i}$ and
$g_{f,b,i}^\star \in \mathbb{R}^{2048}$
denote the predicted and reference feature vectors at the $i$-th spatial position of the $b$-th sample.

Cosine similarity measures the directional agreement
between the predicted and reference feature
vectors:
\begin{equation}
    \operatorname{Cos}(\hat{G}_f,G_f^\star)
    =
    \frac{1}{B}
    \sum_{b=1}^{B}
    \frac{1}{|\Omega_b|}
    \sum_{i\in\Omega_b}
    \frac{
    \hat{g}_{f,b,i}^{\top}
    g_{f,b,i}^\star
    }{
    \|\hat{g}_{f,b,i}\|_2
    \|g_{f,b,i}^\star\|_2
    },
\end{equation}
where $B$ is the number of evaluation samples and
$\Omega_b$ is the set of valid spatial positions across
all views for sample $b$.

Relative L2 error measures the discrepancy in both
feature direction and magnitude:
\begin{equation}
\mathrm{RelL2}
=
\frac{1}{B}
\sum_{b=1}^{B}
\sqrt{
\frac{
\sum_{i\in\Omega_b}
\left\|
\hat{g}_{f,b,i}
-
g^\star_{f,b,i}
\right\|_2^2
}{
\sum_{i\in\Omega_b}
\left\|
g^\star_{f,b,i}
\right\|_2^2
+\epsilon
}
}.
\label{eq:relative_l2}
\end{equation}
where $\|\cdot\|_2$ denotes the Euclidean norm and
$\epsilon$ is a small constant for numerical stability.
The relative L2 error is first computed independently
for each sample and then averaged across the evaluation
set.

We include two reference baselines to assess whether
the predicted future features capture meaningful
future-dependent geometric information. CurrentCopy
uses the current VGGT features as an estimate of future
geometry, serving as a baseline to examine whether
future prediction provides information beyond the
observed geometry. TrainMean replaces the prediction
with a fixed feature mean computed from the training
data, controlling for feature-level statistics without
modeling sample-specific spatial structure. Neither
baseline uses future observations at evaluation time.

Tab.~\ref{tab:supp_feature_metrics} summarizes the feature
alignment metrics and the corresponding closed-loop
success rates.
Higher cosine similarity and lower relative L2
error indicate closer agreement with the VGGT teacher.

\begin{table}[t]
    \centering
    \caption{Feature alignment and closed-loop control
    performance on the 20\% RoboTwin 2.0 subset used for ablation studies.}
    \label{tab:supp_feature_metrics}
    \small
    \setlength{\tabcolsep}{5pt}
    \begin{tabular}{@{}lccc@{}}
        \toprule
        Configuration
        & $\operatorname{Cos}(\hat{{G}}_f,{G}_f^\star)$
        & RelL2
        & Success (\%) \\
        \midrule
        CurrentCopy
        & 0.8804
        & 0.4525
        & --- \\
        TrainMean
        & 0.8829
        & 0.4431
        & --- \\
        \midrule
        Multi-layer variant
        & 0.9302 & 0.3321 & 88.04 \\
        Continued align.
        & 0.9321 & 0.3272 & 90.21 \\
        \textbf{Ours}
        & 0.0741 & 1.2803 & 91.08 \\
        \bottomrule
    \end{tabular}
\end{table}

The results reveal a clear distinction between feature similarity and downstream control. Continued geometric alignment preserves high similarity to VGGT features; nevertheless, our method achieves a higher success rate. This demonstrates that feature similarity and downstream control capture distinct aspects of the learned representations.

These observations indicate that strict feature-level alignment with a generic geometric teacher does not necessarily translate into better manipulation performance. By using geometric alignment to initialize the predictive representation and subsequently allowing action supervision to refine it, our approach adapts the initially geometry-grounded features to  the spatial requirements of downstream action generation.

\section{Real-world Deployment Details}
\label{sec:supp_realworld}
This section describes the real-world deployment setup, including the robot platform and camera configuration, the task decomposition and PCS evaluation protocol, and the policy execution strategy with implementation details.

\begin{figure}[t]
    \raggedleft
    \includegraphics[width=\linewidth]{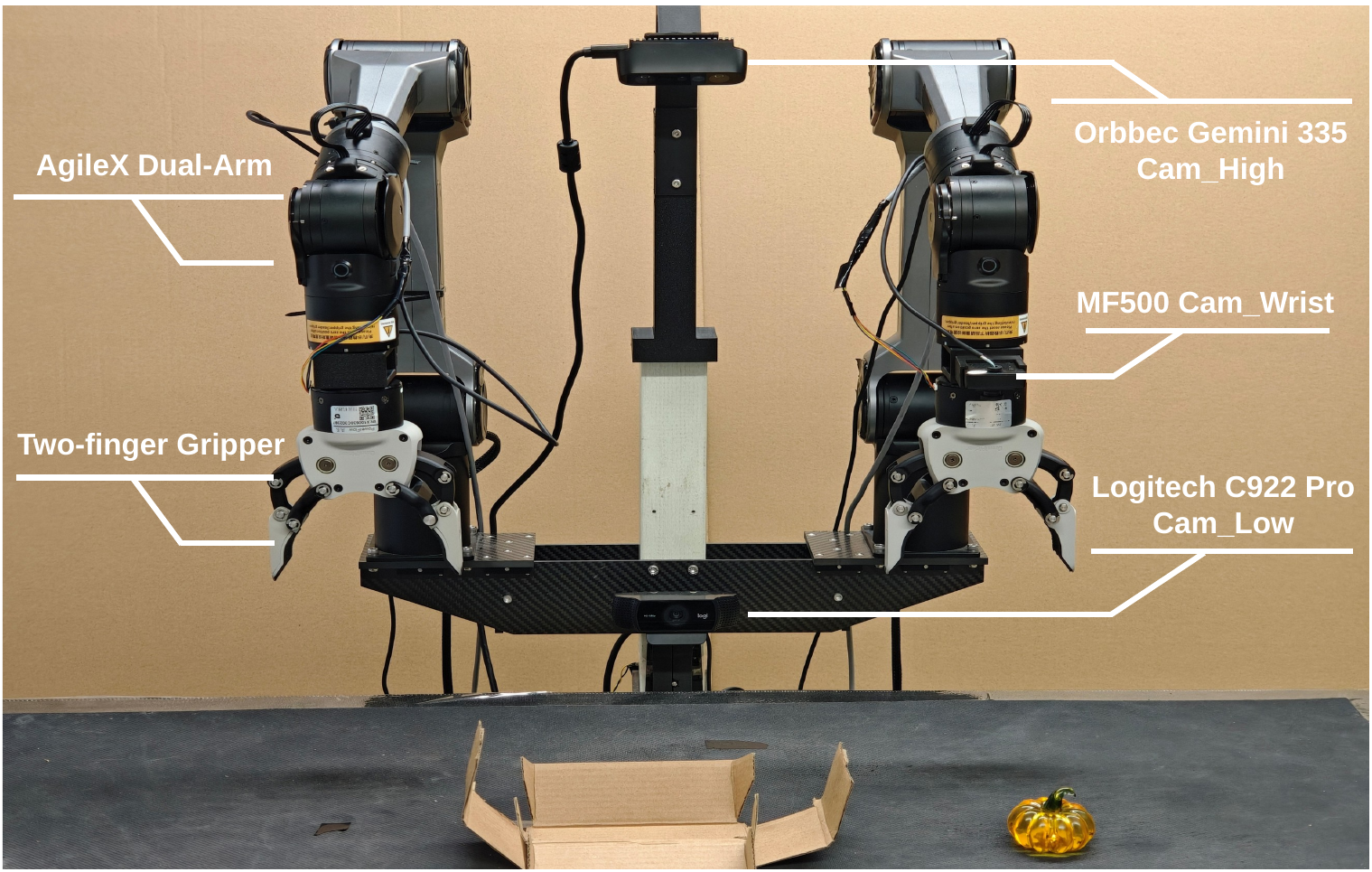}
    \caption{Real-world deployment setup.}
    \label{fig:real_set}
\end{figure}

\begin{table*}[t]
    \centering
    \caption{Subtask decomposition and corresponding completion levels for the three real-world manipulation tasks.}
    \label{tab:supp_pcs_weights}
    \small
    \setlength{\tabcolsep}{5pt}
    \renewcommand{\arraystretch}{1.2}
    \begin{tabular}{@{}cllc@{}}
        \toprule
        Task & Stage & Completion Criterion
        & Completion Level (\%) \\
        \midrule

        \multirow{2}{*}{Place Fruit}
        & Object transfer
        & Transfer the fruit toward the basin
        & 50 \\
        & Object placement
        & Place the fruit inside the basin
        & 100 \\
        \midrule

        \multirow{4}{*}{Stack Blocks}
        & First block grasping
        & Accurately grasp the first block
        & 25 \\
        & First block placement
        & Accurately place the first block
        & 50 \\
        & Second block grasping
        & Accurately grasp the second block
        & 75 \\
        & Second block placement
        & Accurately place the second block on the first block
        & 100 \\
        \midrule

        \multirow{11}{*}{Fold Box}
        & Box pulling
        & Pull the box toward the robot
        & 10 \\
        & Edge flattening
        & Flatten the upper edge of the box
        & 20 \\
        & Box fixation
        & Secure the box with the gripper
        & 30 \\
        & Left bottom folding
        & Fold the left bottom edge
        & 40 \\
        & Right bottom folding
        & Fold the right bottom edge
        & 50 \\
        & Object placement
        & Place the target object inside the box
        & 60 \\
        & Lid pulling
        & Pull the box lid
        & 70 \\
        & Lid folding
        & Fold the lid over the opening
        & 80 \\
        & \multirow{2}{*}{Front edge securing}
        & Secure the left front edge of the lid
        & 85 \\
        &
        & Secure the right front edge of the lid
        & 90 \\
        & Final completion
        & Fully close the lid and place the box at the target position
        & 100 \\
        \bottomrule
    \end{tabular}
\end{table*}

\begin{table}[t]
    \centering
    \caption{Hardware details for real-world deployment.}
    \label{tab:supp_realworld}
    \small
    \setlength{\tabcolsep}{5pt}
    \renewcommand{\arraystretch}{1.15}
    \begin{tabular}{@{}lp{0.45\linewidth}@{}}
        \toprule
        Configuration & Setting \\
        \midrule
        Robot platform
        & AgileX dual-arm robot \\
        Action execution frequency
        & 17 Hz \\
        Command publishing frequency
        & 50 Hz \\
        Action chunk generation interval
        & Approximately 1.0 s \\
        Inference worker
        & Single asynchronous worker \\
        Chunk handover
        & Overlap-weighted chunks \\
        Computing hardware
        & 1$\times$ RTX 4090 \\
        Runtime framework
        & LibTorch with CUDA \\
        \bottomrule
    \end{tabular}
\end{table}

\subsection{Robot platform.}
We deploy GAF-WAM on a dual-arm AgileX~\cite{agilexrobotics} robot equipped with two-finger grippers and a four-camera RGB setup, as illustrated in Fig.~\ref{fig:real_set}. Specifically, the high-view camera is an Orbbec Gemini 335, the low-view camera is a Logitech C922 Pro Stream Webcam, and each arm is equipped with an MF500 wrist-mounted camera. These complementary viewpoints provide both global scene context and gripper-centric observations, supporting coordinated bimanual manipulation.

\subsection{Partial Completion Score: Task Decomposition}
\label{sec:supp_pcs}

To provide a fine-grained assessment of real-world manipulation performance, we decompose each task into ordered subtasks and define the corresponding cumulative completion levels, as summarized in Tab.~\ref{tab:supp_pcs_weights}. For each evaluation trial, we assign the completion level corresponding to the highest sequential milestone achieved, following the criteria specified in the table. The Partial Completion Score (PCS) is then computed as the average task completion rate over 20 real-world evaluation trials, with 100\% indicating full task completion across all trials on average.

\textbf{Place Fruit.}
The task is decomposed into transferring the specified
fruit toward the basin and placing it inside the basin.
As a basic pick-and-place task, it primarily evaluates semantic understanding of language instructions and object-level grasping and placement capabilities.

\textbf{Stack Blocks.}
The task consists of grasping the first block, placing it
in the stacking area, grasping the second block, and
placing it on top of the first block.
This task evaluates the model's ability to understand spatial relationships and execute manipulation under spatial constraints.

\textbf{Fold Box.}
The task is decomposed into ten stages: pulling the box
toward the robot, flattening its upper edge, securing the
box with the gripper, folding the left bottom edge,
folding the right bottom edge, placing the target object
inside, pulling the lid, folding it over the opening,
securing both front edges, and fully closing the lid and
placing the box at the target position.
This task demands more advanced spatial understanding and geometric reasoning to predict the consequences, together with coordinated bimanual control to complete the folding and packing process.

\subsection{Policy execution.}
For real-world deployment, we employ asynchronous
inference and execution with action chunking. The robot
executes previously generated actions at 17~Hz while
the policy predicts the next action chunk.

Additional implementation details of the physical robot
deployment are summarized in Tab.~\ref{tab:supp_realworld}.

\section{Per-task Results}
\label{sec:supp_per_task}

We provide a per-task breakdown of the success rates
reported in Tab.~1 of the main paper. Specifically,
Tab.~\ref{tab:supp_libero_per_task} presents
results on the four LIBERO suites, while
Tab.~\ref{tab:supp_robotwin_per_task} reports the
corresponding results on all 50 RoboTwin 2.0 tasks under
Clean and Randomized conditions. These tables detail the
performance of all compared baselines and our GAF-WAM, complementing the aggregate success rates reported in
the main paper.

\begin{table}[t]
    \centering
    \caption{Inference latency comparison between the RGB-only reference and Ours. All values are arithmetic mean wall-clock times in seconds over the four task-condition cases.}
    \label{tab:supp_latency}
    \small
    \setlength{\tabcolsep}{7pt}
    \renewcommand{\arraystretch}{1.12}
    \begin{tabular}{@{}lcc@{}}
        \toprule
        Metric
        & RGB-only reference
        & Ours \\
        \midrule
        Fixed-input model latency
        & 0.7554 & 0.8695 \\
        Fixed-input policy latency
        & 0.7600 & 0.8745 \\
        Closed-loop model latency
        & 0.7548 & 0.8624 \\
        Closed-loop policy latency
        & 0.7598 & 0.8676 \\
        \midrule
        Chunk wait
        & 1.0372 & 1.1722 \\
        Chunk cycle
        & 2.1083 & 2.2984 \\
        Simulation execution
        & 1.0572 & 1.1144 \\
        \bottomrule
    \end{tabular}
\end{table}

\begin{table*}[p]
    \centering
    \caption{Per-task success rates (\%) across the four LIBERO suites.
    Each task is evaluated over 50 trials.}
    \label{tab:supp_libero_per_task}
    \small
    \setlength{\tabcolsep}{4pt}
    \renewcommand{\arraystretch}{1.25}
    \begin{tabular*}{0.96\textwidth}{@{\extracolsep{\fill}}lp{7.4cm}ccccc@{}}
        \toprule
        Suite & Task & LingBot-VA & Fast-WAM & X-WAM & ACG-WAM & Ours \\
        \midrule
        \multirow{10}{*}{Spatial}
        & Black bowl between plate and ramekin $\rightarrow$ plate & 98 & 100 & 98 & 100 & 100 \\
        & Black bowl next to ramekin $\rightarrow$ plate & 98 & 100 & 100 & 100 & 100 \\
        & Black bowl at table center $\rightarrow$ plate & 96 & 98 & 100 & 100 & 100 \\
        & Black bowl on cookie box $\rightarrow$ plate & 96 & 98 & 100 & 100 & 100 \\
        & Black bowl inside top drawer $\rightarrow$ plate & 90 & 88 & 92 & 94 & 96 \\
        & Black bowl on ramekin $\rightarrow$ plate & 94 & 94 & 96 & 98 & 100 \\
        & Black bowl next to cookie box $\rightarrow$ plate & 98 & 98 & 100 & 100 & 100 \\
        & Black bowl on stove $\rightarrow$ plate & 96 & 98 & 100 & 100 & 100 \\
        & Black bowl next to plate $\rightarrow$ plate & 98 & 98 & 100 & 100 & 100 \\
        & Black bowl on wooden cabinet $\rightarrow$ plate & 90 & 92 & 96 & 100 & 100 \\
        \cmidrule(lr){1-7}

        \multirow{10}{*}{Object}
        & Alphabet soup $\rightarrow$ basket & 100 & 100 & 100 & 100 & 100 \\
        & Cream cheese $\rightarrow$ basket & 100 & 100 & 100 & 100 & 100 \\
        & Salad dressing $\rightarrow$ basket & 98 & 100 & 96 & 100 & 100 \\
        & BBQ sauce $\rightarrow$ basket & 98 & 100 & 94 & 100 & 100 \\
        & Ketchup $\rightarrow$ basket & 100 & 100 & 100 & 100 & 100 \\
        & Tomato sauce $\rightarrow$ basket & 100 & 100 & 100 & 100 & 98 \\
        & Butter $\rightarrow$ basket & 100 & 100 & 100 & 100 & 100 \\
        & Milk $\rightarrow$ basket & 98 & 100 & 96 & 100 & 100 \\
        & Chocolate pudding $\rightarrow$ basket & 98 & 98 & 98 & 100 & 100 \\
        & Orange juice $\rightarrow$ basket & 98 & 100 & 98 & 100 & 100 \\
        \cmidrule(lr){1-7}

        \multirow{10}{*}{Goal}
        & Open middle drawer & 88 & 88 & 44 & 68 & 100 \\
        & Place bowl on stove & 98 & 98 & 90 & 98 & 100 \\
        & Place wine bottle on cabinet & 96 & 96 & 92 & 88 & 92 \\
        & Open top drawer and place bowl inside & 92 & 90 & 72 & 78 & 100 \\
        & Place bowl on cabinet & 100 & 98 & 100 & 92 & 100 \\
        & Push plate to front of stove & 94 & 92 & 60 & 84 & 100 \\
        & Place cream cheese in bowl & 92 & 88 & 92 & 56 & 100 \\
        & Turn on stove & 100 & 100 & 100 & 100 & 100 \\
        & Place bowl on plate & 100 & 100 & 98 & 100 & 100 \\
        & Place wine bottle on rack & 92 & 82 & 64 & 50 & 98 \\
        \cmidrule(lr){1-7}

        \multirow{10}{*}{Long}
        & Place alphabet soup and tomato sauce in basket & 100 & 98 & 98 & 100 & 98 \\
        & Place cream cheese box and butter in basket & 100 & 100 & 100 & 100 & 100 \\
        & Turn on stove and place moka pot on it & 96 & 84 & 66 & 88 & 98 \\
        & Place bowl in bottom drawer and close it & 98 & 94 & 98 & 98 & 98 \\
        & Place two mugs on their respective plates & 100 & 98 & 96 & 100 & 100 \\
        & Place book in back compartment of caddy & 98 & 94 & 84 & 98 & 100 \\
        & Place mug on plate and pudding to its right & 98 & 94 & 100 & 96 & 98 \\
        & Place alphabet soup and cream cheese box in basket & 100 & 100 & 100 & 100 & 100 \\
        & Place both moka pots on stove & 96 & 82 & 80 & 96 & 96 \\
        & Place mug in microwave and close it & 92 & 78 & 78 & 92 & 94 \\
        \midrule
        \multicolumn{2}{c}{\textbf{Overall}}
        & \textbf{96.85} & \textbf{95.40} & \textbf{91.90} & \textbf{94.35} & \textbf{99.15} \\
        \bottomrule
    \end{tabular*}
\end{table*}

\begin{table*}[p]
    \centering
    \caption{Per-task success rates (\%) on RoboTwin 2.0
    under Clean and Randomized conditions.
    Each task is evaluated over 100 trials.}
    \label{tab:supp_robotwin_per_task}
    \footnotesize
    \setlength{\tabcolsep}{4pt}
    \renewcommand{\arraystretch}{1.177}
    \begin{tabular*}{0.96\textwidth}{@{\extracolsep{\fill}}p{4.4cm}*{10}{c}@{}}
        \toprule
        \multirow{2}{*}{Task}
        & \multicolumn{2}{c}{LingBot-VA}
        & \multicolumn{2}{c}{Fast-WAM}
        & \multicolumn{2}{c}{X-WAM}
        & \multicolumn{2}{c}{ACG-WAM}
        & \multicolumn{2}{c}{Ours} \\
        \cmidrule(lr){2-3}
        \cmidrule(lr){4-5}
        \cmidrule(lr){6-7}
        \cmidrule(lr){8-9}
        \cmidrule(lr){10-11}
        & Clean & Rand.
        & Clean & Rand.
        & Clean & Rand.
        & Clean & Rand.
        & Clean & Rand. \\
        \midrule
        \texttt{adjust\_bottle} & 96 & 97 & 100 & 100 & 100 & 100 & 100 & 100 & 100 & 100 \\
        \texttt{beat\_block\_hammer} & 95 & 97 & 99 & 94 & 97 & 96 & 93 & 94 & 100 & 99 \\
        \texttt{blocks\_ranking\_rgb} & 99 & 99 & 100 & 100 & 98 & 98 & 95 & 95 & 99 & 98 \\
        \texttt{blocks\_ranking\_size} & 99 & 91 & 93 & 81 & 82 & 79 & 71 & 80 & 76 & 81 \\
        \texttt{click\_alarmclock} & 100 & 100 & 99 & 100 & 99 & 100 & 100 & 100 & 100 & 100 \\
        \texttt{click\_bell} & 100 & 100 & 100 & 100 & 100 & 100 & 100 & 100 & 100 & 100 \\
        \texttt{dump\_bin\_bigbin} & 93 & 95 & 98 & 97 & 96 & 94 & 99 & 91 & 95 & 96 \\
        \texttt{grab\_roller} & 100 & 100 & 100 & 100 & 100 & 99 & 100 & 100 & 100 & 100 \\
        \texttt{handover\_block} & 100 & 90 & 96 & 74 & 90 & 84 & 59 & 66 & 98 & 94 \\
        \texttt{handover\_mic} & 92 & 93 & 99 & 100 & 88 & 86 & 99 & 100 & 100 & 100 \\
        \texttt{hanging\_mug} & 27 & 32 & 58 & 51 & 43 & 54 & 66 & 75 & 70 & 59 \\
        \texttt{lift\_pot} & 100 & 100 & 100 & 100 & 99 & 98 & 99 & 99 & 100 & 100 \\
        \texttt{move\_can\_pot} & 94 & 91 & 86 & 89 & 77 & 84 & 88 & 91 & 99 & 99 \\
        \texttt{move\_pillbottle\_pad} & 100 & 99 & 99 & 99 & 94 & 91 & 93 & 98 & 100 & 100 \\
        \texttt{move\_playingcard\_away} & 100 & 100 & 100 & 100 & 99 & 100 & 96 & 95 & 99 & 100 \\
        \texttt{move\_stapler\_pad} & 64 & 67 & 77 & 69 & 60 & 70 & 86 & 82 & 86 & 93 \\
        \texttt{open\_laptop} & 97 & 93 & 99 & 100 & 98 & 99 & 98 & 99 & 93 & 93 \\
        \texttt{open\_microwave} & 56 & 78 & 48 & 40 & 85 & 93 & 100 & 97 & 64 & 54 \\
        \texttt{pick\_diverse\_bottles} & 95 & 90 & 83 & 88 & 93 & 90 & 79 & 83 & 93 & 95 \\
        \texttt{pick\_dual\_bottles} & 100 & 98 & 100 & 96 & 99 & 100 & 92 & 95 & 100 & 100 \\
        \texttt{place\_a2b\_left} & 98 & 91 & 94 & 96 & 89 & 91 & 96 & 94 & 97 & 94 \\
        \texttt{place\_a2b\_right} & 99 & 91 & 96 & 94 & 89 & 88 & 93 & 93 & 99 & 98 \\
        \texttt{place\_bread\_basket} & 96 & 93 & 95 & 94 & 89 & 91 & 91 & 87 & 92 & 93 \\
        \texttt{place\_bread\_skillet} & 93 & 94 & 91 & 96 & 92 & 85 & 93 & 87 & 97 & 93 \\
        \texttt{place\_burger\_fries} & 96 & 95 & 95 & 98 & 98 & 98 & 98 & 97 & 99 & 97 \\
        \texttt{place\_can\_basket} & 80 & 80 & 69 & 63 & 82 & 88 & 78 & 83 & 62 & 50 \\
        \texttt{place\_cans\_plasticbox} & 100 & 99 & 99 & 97 & 98 & 98 & 97 & 100 & 97 & 98 \\
        \texttt{place\_container\_plate} & 99 & 95 & 99 & 98 & 98 & 100 & 99 & 99 & 100 & 99 \\
        \texttt{place\_dual\_shoes} & 90 & 89 & 94 & 91 & 80 & 83 & 93 & 99 & 90 & 93 \\
        \texttt{place\_empty\_cup} & 100 & 100 & 100 & 100 & 96 & 97 & 98 & 99 & 100 & 100 \\
        \texttt{place\_fan} & 90 & 87 & 97 & 93 & 87 & 92 & 97 & 87 & 99 & 96 \\
        \texttt{place\_mouse\_pad} & 94 & 91 & 82 & 90 & 82 & 80 & 70 & 71 & 96 & 95 \\
        \texttt{place\_object\_basket} & 80 & 85 & 82 & 83 & 84 & 86 & 82 & 82 & 85 & 82 \\
        \texttt{place\_object\_scale} & 100 & 91 & 95 & 94 & 93 & 94 & 90 & 90 & 99 & 100 \\
        \texttt{place\_object\_stand} & 99 & 98 & 87 & 89 & 100 & 95 & 97 & 98 & 94 & 97 \\
        \texttt{place\_phone\_stand} & 94 & 97 & 99 & 98 & 72 & 83 & 88 & 80 & 100 & 99 \\
        \texttt{place\_shoe} & 97 & 92 & 97 & 99 & 98 & 98 & 99 & 97 & 98 & 96 \\
        \texttt{press\_stapler} & 74 & 83 & 92 & 95 & 92 & 87 & 95 & 100 & 53 & 34 \\
        \texttt{put\_bottles\_dustbin} & 71 & 78 & 92 & 89 & 91 & 95 & 70 & 68 & 98 & 97 \\
        \texttt{put\_object\_cabinet} & 83 & 83 & 91 & 94 & 67 & 73 & 78 & 64 & 92 & 89 \\
        \texttt{rotate\_qrcode} & 94 & 92 & 89 & 92 & 75 & 88 & 74 & 67 & 89 & 86 \\
        \texttt{scan\_object} & 93 & 87 & 94 & 90 & 89 & 77 & 94 & 85 & 91 & 89 \\
        \texttt{shake\_bottle} & 100 & 100 & 100 & 100 & 99 & 100 & 100 & 99 & 100 & 100 \\
        \texttt{shake\_bottle\_horizontally} & 100 & 98 & 100 & 100 & 100 & 100 & 100 & 97 & 100 & 100 \\
        \texttt{stack\_blocks\_three} & 99 & 98 & 96 & 97 & 96 & 97 & 94 & 95 & 100 & 99 \\
        \texttt{stack\_blocks\_two} & 100 & 100 & 100 & 99 & 100 & 100 & 100 & 100 & 100 & 100 \\
        \texttt{stack\_bowls\_three} & 85 & 80 & 82 & 87 & 84 & 84 & 79 & 84 & 80 & 83 \\
        \texttt{stack\_bowls\_two} & 96 & 94 & 97 & 94 & 99 & 96 & 98 & 99 & 95 & 92 \\
        \texttt{stamp\_seal} & 95 & 97 & 92 & 94 & 96 & 98 & 96 & 90 & 99 & 100 \\
        \texttt{turn\_switch} & 56 & 46 & 61 & 63 & 65 & 57 & 74 & 58 & 76 & 78 \\
        \midrule
        \textbf{Overall}
        & \textbf{91.16} & \textbf{90.28}
        & \textbf{91.82} & \textbf{90.90}
        & \textbf{89.54} & \textbf{90.28}
        & \textbf{90.48} & \textbf{89.78}
        & \textbf{92.98} & \textbf{91.76} \\
        \bottomrule
    \end{tabular*}
\end{table*}

\section{Inference Efficiency Analysis}
\label{sec:supp_efficiency}

We evaluate the additional inference cost introduced by
geometric conditioning by comparing our method with an
RGB-only reference under matched inference settings.
The measurements are conducted using a single policy
process on an NVIDIA H200 GPU with PyTorch 2.7.1 and
CUDA 12.8. Both configurations use BF16 precision,
batch size 1, noise shift 5, classifier-free
guidance scale 1, and an action horizon of 32 with
24-step execution before replanning.
All timed measurements are synchronized with CUDA, and reported values are arithmetic means.
The evaluation covers Hanging Mug and Stack Blocks from RoboTwin 2.0 under both Clean and Randomized conditions.

\subsection{Measurement Protocol}
\label{sec:supp_latency_protocol}

Model latency measures the inference time of the core model.
Policy latency includes both model inference and the additional policy-level wrapper.
These two latency measurements are recorded as nested timings  within the same invocation.
We evaluate latency under both fixed-input and closed-loop settings. Fixed-input evaluation repeatedly processes the same observations, with five warm-up calls followed by 20 measured calls per case.
In contrast, the Closed-loop evaluation measures the timing during
sequential environment interaction with updated observations. Each case consists of 10 consecutive action chunks.
No additional warm-up is performed for closed-loop evaluation.

Simulation execution measures the time required by the
environment to execute an individual action chunk. To further
characterize asynchronous execution, we report chunk wait,
defined as the interval between the completion of previous
chunk and the start of actions in the next chunk, and
chunk cycle, defined as the interval between the start times
of two consecutive action chunks.
Chunk wait and chunk cycle are averaged over 36 inter-chunk intervals per model, while simulation execution is measured over all 40 chunks.

\subsection{Latency Comparison}
\label{sec:supp_latency_results}

Tab.~\ref{tab:supp_latency} compares our inference latency
with the RGB-only reference.
The results characterize the additional computational cost of geometric conditioning and its compatibility with asynchronous execution.

\paragraph{Additional inference cost. }
Under fixed-input evaluation, geometric conditioning increases model latency and policy latency by approximately 15.1\%. A similar trend is observed under closed-loop evaluation, where both latencies exhibit an increase of approximately 14.2\%.
The consistent relative increases across the two settings indicate that the additional computational cost remains stable during environment interaction. Moreover, the close agreement between the latency increases at the model and policy levels suggests that most of the additional cost originates from the geometric modules, with limited contribution from the policy-level wrapper.

\paragraph{Asynchronous execution.} Geometric conditioning increases chunk wait and chunk cycle times by approximately 13.0\% and 9.0\%, respectively, while simulation execution time increases by approximately 5.4\%. Nevertheless, the asynchronous execution pipeline remains operational, with all evaluated action chunks completing their intended execution intervals. These results demonstrate that GAF-WAM can incorporate predictive geometry with moderate additional computational cost while retaining compatibility with asynchronous WAM execution.

\end{document}